%% file: main.tex
\documentclass[11pt]{article}
\usepackage[margin=1in]{geometry}
\usepackage[T1]{fontenc}
\usepackage{lmodern}
\usepackage{etoc}
\usepackage{amsmath,amssymb,amsthm}
\usepackage{graphicx,booktabs}
\usepackage[most]{tcolorbox}
\usepackage[numbers,sort&compress]{natbib}
\usepackage{xcolor,microtype,lineno,needspace}
\usepackage{algorithm,algpseudocode}
\usepackage{hyperref}
\hypersetup{colorlinks=true,linkcolor=blue!45!black,citecolor=blue!45!black,urlcolor=blue!45!black,
 pdftitle={Source inversion: connecting sources through language-model representations}}
\usepackage[capitalise,nameinlink,noabbrev]{cleveref}
\newtheorem{theorem}{Theorem}

\newcommand{\isaac}[1]{{\color{violet} \bf (Isaac: #1)}}

\newtheorem{definition}{Definition}
\newtheorem{problem}{Problem}
\newtheorem{lemma}{Lemma}
\renewcommand*{\i}{\imath}

\usepackage{natbib}
\input{command}
\addtocontents{toc}{\protect\setcounter{tocdepth}{-1}}

\newsavebox{\authmarkbox}
\newcommand{\authmark}[1]{%
  \begingroup
  \sbox{\authmarkbox}{\textsuperscript{\ensuremath{#1}}}%
  \rlap{\makebox[\wd\authmarkbox][l]{,}}%
  \usebox{\authmarkbox}%
  \endgroup
}

\title{\vspace{-1.75\baselineskip}Source inversion: finding sources through\\ 
internal language-model representations}

\author{%
  \begin{minipage}{0.94\textwidth}
    \centering
    \itshape
    Zitao~Song\authmark{\ast\dagger}
    Isaac~Hubbard\authmark{\ast\dagger}
    Alaina~Hogan\authmark{\dagger}
    Marc~A.~Tunnell\authmark{\dagger}
    Surya~Appana\authmark{\dagger}
    Zhiyao~Xu\authmark{\dagger}
    Sanchay~Devnath\authmark{\dagger}
    Eric~Lee\authmark{\ddagger}
    Debsindhu~Bhowmik\authmark{\ddagger}
    Ramakrishnan~Kannan\authmark{\ddagger}
    David~F.~Gleich\textsuperscript{\ensuremath{\dagger}}
    \endgraf\vspace{0.75em}
    {\normalfont\footnotesize
      \textsuperscript{\(\ast\)} Co-first authors
      \qquad
      \textsuperscript{\(\dagger\)} Purdue University 
      \qquad 
      \textsuperscript{\(\ddagger\)} Oak Ridge National Laboratory
    }
  \end{minipage}%
}

\date{Working preprint}

\hypersetup{
  pdftitle={Source inversion: finding sources through internal language-model representations},
  pdfauthor={Zitao Song, Isaac Hubbard, Alaina Hogan,
    Marc A. Tunnell, Surya Appana, Zhiyao Xu, Sanchay Devnath,
    Eric Lee, Debsindhu Bhowmik, Ramakrishnan Kannan,
    David F. Gleich}
}

\begin{document}

\maketitle
\begin{center}
\end{center}    

\begingroup
\renewcommand{\thefootnote}{}
\footnotetext{%
This manuscript has been authored in part by UT-Battelle, LLC under Contract No. DE-AC05-00OR22725 with the U.S. Department of Energy. This research used resources of the Oak Ridge Leadership Computing Facility at the Oak Ridge National Laboratory, which is supported by the Office of Science of the U.S. Department of Energy under Contract No. DE-AC05-00OR22725. The United States Government retains and the publisher, by accepting the article for publication, acknowledges that the United States Government retains a non-exclusive, paid-up, irrevocable, world-wide license to publish or reproduce the published form of this manuscript or allow others to do so, for United States Government purposes. The Department of Energy will provide public access to these results of federally sponsored research in accordance with the DOE Public Access Plan (\url{https://www.energy.gov/doe-public-access-plan}).%
}
\endgroup 

\vspace{-4\baselineskip}
\begin{abstract}
When language models are used to predict continuations of a provided prompt, there is no natural mechanism to reference their training data directly in a response. 
Previous studies found that models are often capable of regenerating text from pre-training data almost verbatim when given a partial prompt, supporting the view that substantial source-specific information is retained in their weights. This finding correlates with a view of language models as building lossy compressions of their training data. We start with a simple question: if the weights encode information about training data, can we use them to identify sources? Concretely, we study how to use a model's internal representations or hidden states to recover training data sources associated with a model's response to a prompt. We investigate three transformer-based models. First, we use a simple, Llama-like model to explain our ideas. Then we scale up to OLMo-2, which is a family of open-weight models with full access to training data, along with GenSLMs (genome-scale language models) to show that this works beyond just language prediction. The key message is that the output from the transformer blocks, averaged over prompt tokens, is a useful signature for sources in pre-training data. Using these signatures, we demonstrate the ability to accurately identify source data associated with example prompts. In a benchmark of around 1M text documents, OLMo-2 7B places correct source documents among the first 10 candidates for 88.70\% of query passages. In a million-gene GenSLMs collection, a single averaged vector recovers the correct protein family for 97.3\% of query genes. Together, these results show that language models can supply compact, effective source indices from their own representations.
\end{abstract}

\section{Introduction}\label{sec:intro}
Large language models (LLMs) learn to predict successive tokens from vast collections of text, enabling them to answer questions using information internalized during pretraining~\citep{brown2020}. However, standard next-token predictions in LLMs do not expose a direct provenance link between a generated answer and the specific training documents from which that knowledge was acquired. 

This challenge has motivated two primary lines of research. The first aims to improve factual grounding via Retrieval-Augmented Generation (RAG)~\citep{lewis2020}, which injects relevant external information directly into the model's context window. Yet, RAG typically relies on an independent, contrastively trained external retriever~\citep{qwen2025} that is neither optimized for nor restricted to the model's own pretraining corpus. The second approach tackles training data attribution directly using influence functions~\citep{grosse2023studying}; however, this requires very expensive computations such as inverse-Hessian-vector products or additional gradient steps~\citep{berdoz2026data}. Furthermore, both paradigms struggle to generalize to specialized scientific domains, such as genomic language modeling \citep{zvyagin2023}. In these settings, RAG-like methods falter because off-the-shelf retrievers are rarely trained on biological sequence data, while influence functions face computational bottlenecks when scaling to pretraining corpora containing hundreds of millions of sequences.

In the meantime, a growing body of literature regards LLMs as lossy compression engines~\cite{deletang2024}. They distill a training corpus into parameters, preserving statistical regularities while discarding raw data. Lossy, however, does not mean non-identifiable. Recent work shows LLMs memorize and reproduce substantial portions of their training data, including copyrighted books~\cite{chang2023}, code snippets~\citep{gurioli2026efficient,almufarreh2025ethical},  and personally identifiable information~\cite{carlini2021,nasr2025scalable}, with memorization scaling predictably with model size~\cite{carlini2023}. If the parameters retain enough source-specific patterns to be recalled verbatim, they \emph{must also} persist in the hidden-state geometry -- and, thus, we should be able to recover them.

\begin{tcolorbox}[
    arc=4mm,
    colframe=white,
    colback=white
]
\emph{We therefore seek the tractable middle ground of identifying specific pretraining documents that can be directly traced to the internal representations during a model response. }
\end{tcolorbox}


We introduce the term \emph{source inversion} to describe the task of identifying candidate source documents directly from a model's internal representations. This terminology reflects the direction of inquiry from the internal representations computed during model inference back to the specific pretraining records that informed them. Our motivating question is whether these internal representations retain sufficient signal to enable this mapping -- even when the model is trained autoregressively, and the generated text does not verbatim reproduce its source.

For clarity, we assume a frozen language model, access to its hidden states after each transformer layer, and full access to its pretraining corpus. To conduct this search, we leverage the model's \emph{hidden states}, which are the numerical vectors produced at each residual layer of the transformer as the model processes or generates tokens.  A source inversion query can consist of either a static passage with a known source or an actively generated response whose provenance is under investigation. Notably, a generated response may map to multiple training records, particularly when information is duplicated across documents or synthesized during decoding. Because autoregressive transformers employ causal attention~\citep{vaswani2017attention}, a hidden state inherently encodes both the token at its specific position and the entire preceding context. Consequently, the states associated with a generated sentence carry not just the sentence itself, but the full contextual history of the prompt and prior generations \citep{behnamghader2024llm2vec}. 

\begin{figure}[t!]
  \centering
  \includegraphics[width=\linewidth]{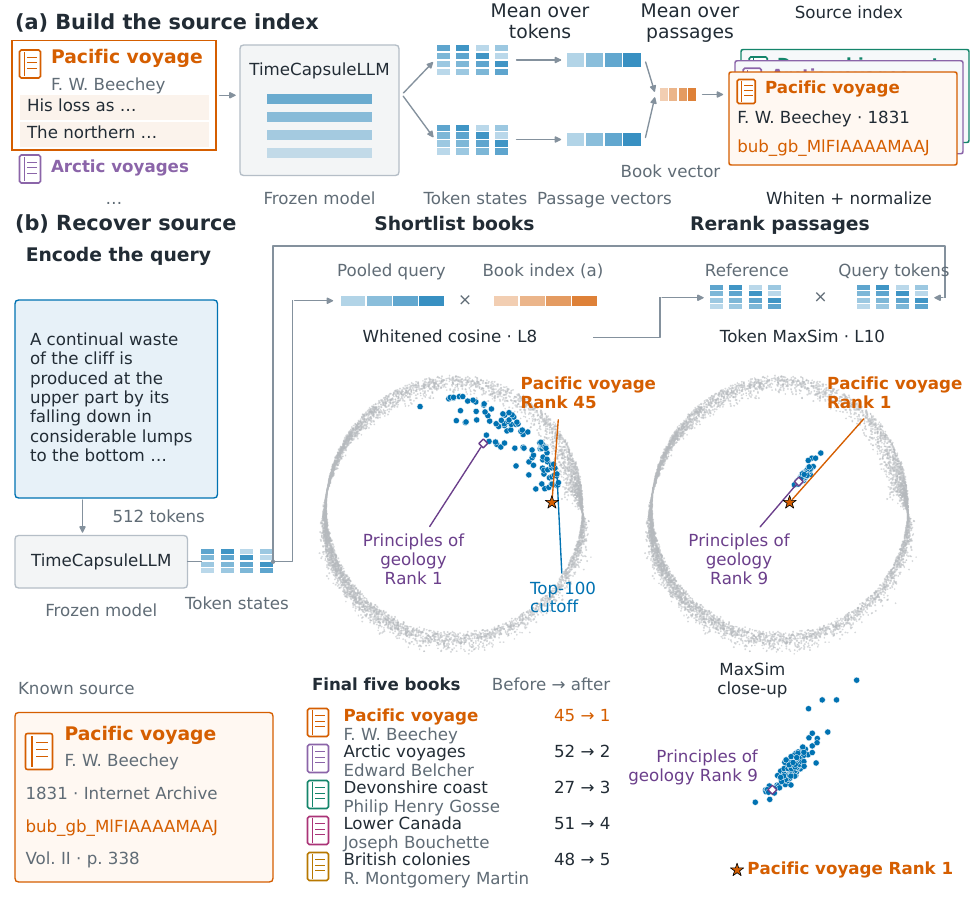}
  \caption{%
  \textbf{Source inversion with TimeCapsuleLLM.}
  (\textbf{a}) Passages from Victorian literature are considered as sources. Each passage is encoded independently by TimeCapsuleLLM itself, averaged over tokens, and then within books, to build an identifier for a source.
 (\textbf{b}) Source inversion steps: An encoded held-out passage is first matched against the index (book centroids in this plot) through cosine similarity,
  and re-ranked at token level with index passages from the top-$K$ shortlist.
  The angular views show centroid shortlisting and how re-ranking helps source recovery on \textit{Pacific Voyage}.}
  \label{fig:timecapsule-example}
\end{figure}


To get the idea across, we first demonstrate source inversion using TimeCapsuleLLM, a 1.2B Llama-like model~\citep{touvron2023llamaopenefficientfoundation} pretrained on London texts from 1800--1875~\citep{timecapsule}. The task is to identify the correct source book given an input passage. As depicted in \cref{fig:timecapsule-example}, our pipeline begins by partitioning the pretraining corpus into an index set and a held-out evaluation set. For the indexed data, we process each passage through TimeCapsuleLLM, extracting the internal hidden states across all transformer layers. To construct our retrieval index, we compute passage-level representations by averaging the hidden states across tokens, and subsequently compute book-level representations by averaging across the passages. Given a held-out query passage, we first retrieve candidate matches using cosine similarity between the pooled vectors, followed by a token-level re-ranking step using MaxSim~\citep{khattab2020}. Although we extract states from all layers, our evaluation isolates specific layers. Detailed configurations, including layer selection and the application of PCA whitening to normalize the vector space, are deferred to \cref{sec:methods}.

\begin{figure}[t]
  \centering
  \includegraphics{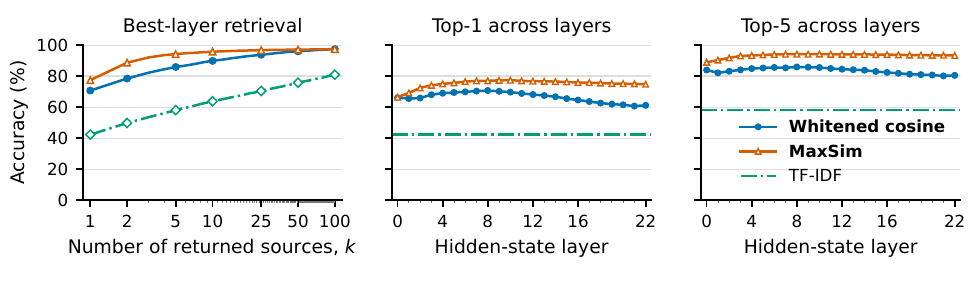}
  \caption{%
  \textit{Left}: Top-K accuracy of using the best layer for source inversion on TimeCapsuleLLM; the horizontal axis is logarithmic.
  \textit{Middle and right}: Top-1 and Top-5 layerwise accuracy of source inversion on TimeCapsuleLLM. Bold text in the legend indicates the proposed methods using TimeCapsuleLLM's internal representation for source inversion but under different retrieval techniques.
  }
  \label{fig:timecapsule-quality}
\end{figure}

To evaluate how often retrieval of the correct source succeeds beyond this example, \cref{fig:timecapsule-quality} evaluates recovery of the known source for 10k randomly-selected held-out passages among around 6k candidate books.
These results show that we have the correct passage within the top 2 sources using the MaxSim based reranking in 88.6\% of the tests.

In the remainder of this paper, we further explore source inversion through two case studies. In \cref{sec:results-olmo}, we focus on OLMo-2~\citep{olmo2025}, a suite of fully open-source language models ranging from 1B to 32B parameters developed by the Allen Institute for AI. Because both its model weights and pretraining corpus are publicly available, we can extract its internal representations while constructing a comprehensive search index of its exact training data. Adapting our experimental setup from TimeCapsuleLLM, we find that OLMo-2's internal representations achieve an 88.7\% top-10 accuracy (R@10) on known sources, holding a distinct advantage over standard retrieval baselines such as BM25~\citep{robertson2009} and Qwen3~\citep{qwen2025}. Extending this framework to active text generation yields more nuanced results; nevertheless, it demonstrates that dynamic source inversion remains viable, maintaining top-1 accuracies (R@1) between 30\% and 50\% depending on the specific generation task.

Source attribution is of particular relevance to foundation models applied to scientific domains, where understanding the provenance of a prediction is critical. In \cref{sec:results-genslm}, our second case study evaluates the GenSLM models of \citep{zvyagin2023}. These are fully open-source genomic language models spanning 25M to 25B parameters, designed to predict DNA sequences. The pretraining corpus of genomic sequences is publicly available~\citep{bvbrc}, allowing us to rigorously test source inversion in this context. Specifically, we investigate the extent to which GenSLM's internal representations can accurately map a DNA sequence back to its genus of origin and protein function family. Our method achieves exceptionally high accuracy in this setting, correctly attributing over 97\% of the evaluated test sequences to their true protein families.

\section{Results for Open Language Model: OLMo-2}\label{sec:results-olmo}


\label{sec:olmo_results}
\begin{figure}[t]
    \centering
    \includegraphics[width=0.99\linewidth]{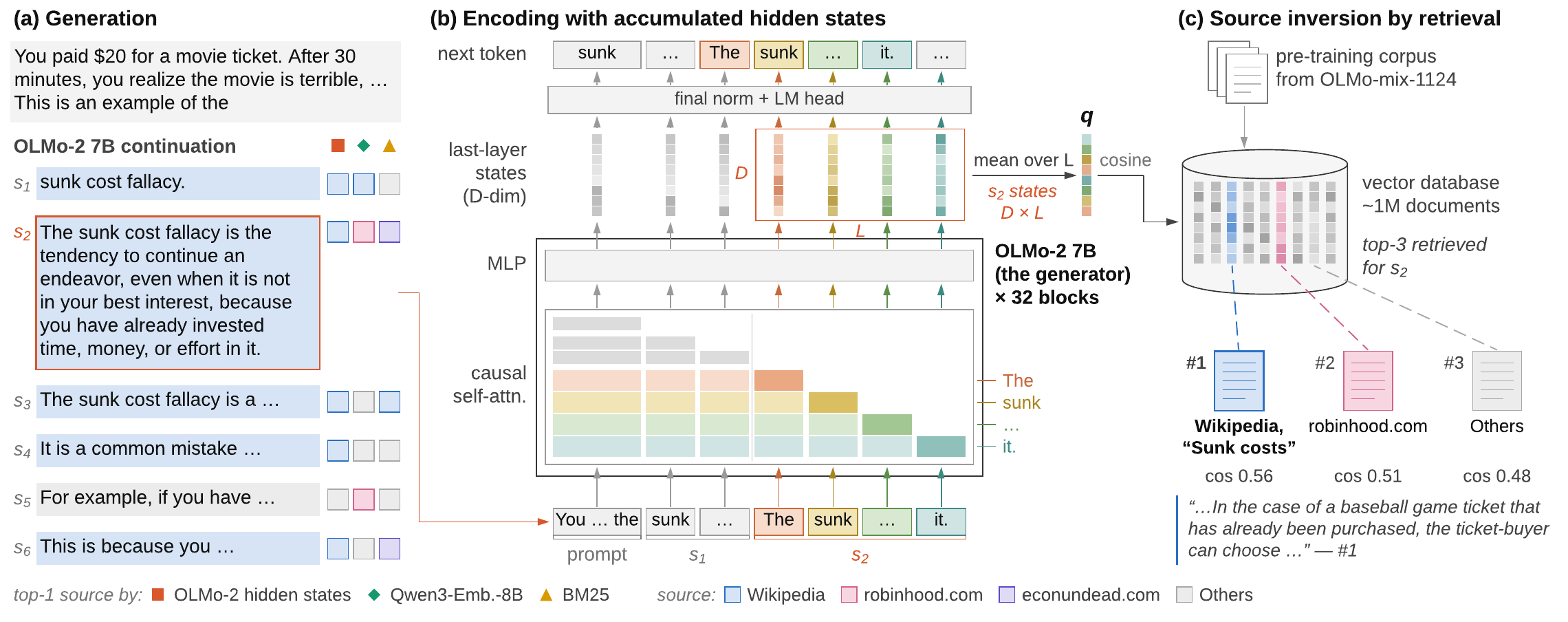}
   \caption{\textbf{Source inversion using the model's own hidden states on OLMo-2.}
\textbf{a,} OLMo-2 7B generates a continuation of a given prompt, and each completed sentence ($s_1$--$s_6$) is traced against a one-million-document index sampled from its own pretraining corpus. Colored boxes indicate the top-ranked (R@1) document retrieved by OLMo-2's hidden states, Qwen3-Embedding-8B, and BM25.
\textbf{b,} Because of causal attention, the boxed final-layer hidden states at the positions corresponding to $s_2$ inherently encode context from both the prompt and all preceding sentences.
\textbf{c,} The mean-pooled query representation $q$ is compared via cosine similarity against the offline-computed 1M search index. For $s_2$, the top retrieved document is the Wikipedia article ``Sunk costs'' (cosine score 0.56), where the best-matching index describes an analogous decision involving a baseball ticket.}

    \label{fig:thumbnail}
\end{figure}

We now investigate whether a large language model trained on a diverse corpus can trace text back to its own training documents just like TimeCapsuleLLM did. To test this, we use OLMo-2~\citep{olmo2025} base checkpoints at 1B and 7B parameters. We sample 1 million documents uniformly from its pretraining mixture, \texttt{olmo-mix-1124} (which consists of 96\% web pages), as the target sources. Each document is split into chunks of approximately 2,000 characters (averaging 440 tokens); for each document, one chunk is held out as a test query, one as a validation query, and the remainder forms the retrieval index. Our major task is to identify the known source (a training document in this setting), given a query from the test chunk or its continuation. A query's source is considered \emph{recovered} if its original document is ranked first (R@1).

Regarding the performance of source inversion on OLMo-2, we compare its internal representations against two dedicated text retrievers: BM25~\citep{robertson2009}, a tuned lexical ranker, and Qwen3-Embedding-8B~\citep{qwen2025}, a dense embedding model that ranks among the top five for English text on the Massive Text Embedding Benchmark (MTEB) leaderboard as of November 2026~\citep{muennighoff2023mteb}. Notably, neither baseline retriever is specifically designed to trace a model's training data. The overall experimental procedure is illustrated in \Cref{fig:thumbnail}.

We present our findings in the following three stages, progressing from static text retrieval to dynamic source attribution during text generation. First, we evaluate the baseline capability of OLMo-2's hidden states to identify the source of held-out pretraining chunks. Next, we investigate how well these states trace generated continuations from the held-out chunks. Finally, we benchmark the speed-accuracy trade-offs of our approach against baseline text retrievers when tracing the model's answers to domain-specific requests that simulate real-world applications.

\begin{figure}
    \centering
    \includegraphics[width=0.99\linewidth]{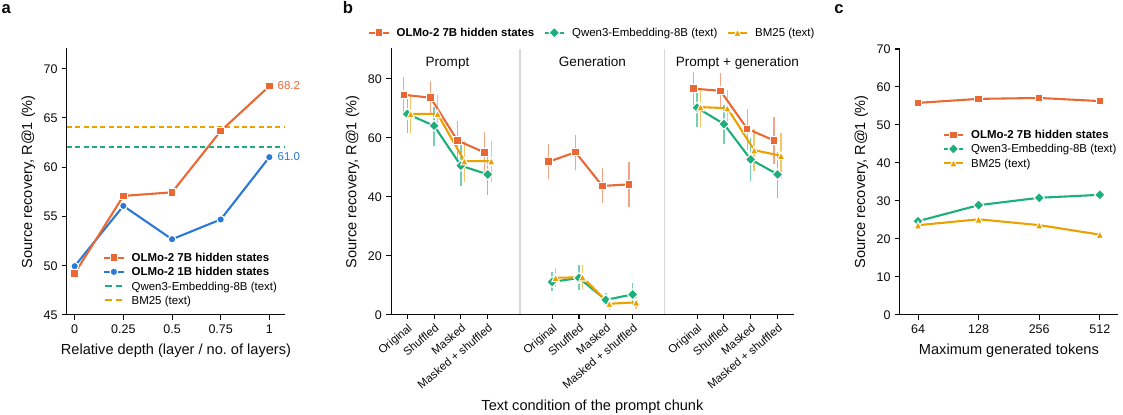}
    \caption{
\textbf{a,} Layer-wise source inversion accuracy for OLMo-2 1B and 7B on held-out chunks sampled from the 1M-document index.
\textbf{b,} Source recovery performance under various prompt perturbations: unaltered (original), sentence shuffling, entity and number replacement (masked), or both. Across all three query formulations (\emph{prompt}, \emph{generation}, and \emph{prompt + generation}), OLMo-2's hidden states consistently outperform dedicated retrieval baselines. Error bars denote 95\% bootstrap confidence intervals over the sampled chunks. Detailed numbers are in \cref{tab:olmo-mask}.
\textbf{c,} Source recovery accuracy as a function of generated sequence length. OLMo-2's hidden states maintain high accuracy as the number of generated tokens increases, strictly outperforming text-based retrieval methods.}

    \label{fig:decode}
\end{figure}

\paragraph{Tracing the source of pretraining documents.}
Out of the one million documents sampled from OLMo-2's pretraining corpus, OLMo-2 7B successfully ranks the true source of a held-out test chunk first (R@1) in 68.2\% of cases, and within the top 10 (R@10) in 86.8\%. This outperforms both dedicated retrieval baselines: BM25 achieved 64.1\% R@1, and Qwen3-Embedding-8B reached 62.1\%. For both the 1B and 7B models, the final layer yields the highest retrieval accuracy (\cref{fig:decode}a), with recovery accuracy demonstrating a general increasing trend from shallower to deeper layers. This contrasts with previous findings that intermediate layers often produce stronger general-purpose embeddings~\citep{skean2025layer}, as well as our observations with GenSLMs, which peaked in their middle layers (\cref{sec:results-genslm}). One possible explanation for this discrepancy is the difference in model architecture. Whereas GenSLMs adapt a classic GPT-2 or GPT-NeoX architecture \citep{radford2019,black2022gpt}, OLMo-2 employs a modern GPT modification featuring RMSNorm \citep{zhang2019root} and pre-norm structures. In these modern architectures, the residual stream more stably preserves and accumulates fine-grained historical context without suffering from representation bottlenecks. Consequently, while broad semantic features might resolve in middle layers, the highly specific signal required for document-level source attribution continues to accumulate monotonically, culminating at the final layer. This also aligns with the contemporary practice of extracting embeddings from the final layer of modern decoder-only models~\citep{behnamghader2024llm2vec,wang2024e5mistral,qwen2025}.

In addition, we observe that retrieval performance also scales with model size: in~\cref{fig:decode}a, the 7B model outperforms the 1B model at every sampled depth (excluding token embeddings), including a 7.2-point margin at the final layer. Notably, only the 7B model's final layer surpasses the BM25 baseline (by 4.1 points). Given that larger language models memorize a greater fraction of their training data~\citep{carlini2023}, we hypothesize that scaling to larger architectures, such as the publicly released OLMo-2 32B, will yield even higher source recovery rates, though we leave this empirical validation for future work.

\paragraph{Tracing the source of generated content prompted by held-out chunks.}
While it is expected that OLMo-2's hidden states effectively retrieve source documents using verbatim held-out chunks, our primary objective is to trace the provenance of \emph{generated} text. We therefore prompt OLMo-2 7B to continue each held-out chunk and construct retrieval queries from the hidden states of the resulting generation (see \cref{fig:thumbnail}). We define three query types: a \emph{generation} query averages states exclusively at generated positions; a \emph{prompt + generation} query averages states from the first prompt token to the final generated token; and a \emph{prompt} query uses only the held-out chunk. Using the generation alone, OLMo-2's hidden states recover the source documents significantly more accurately than either text-based retriever across all generation lengths up to 512 tokens (\cref{fig:decode}c). 


To investigate why OLMo's hidden states outperform other text retrievers and the nature of the information encoded by them, we perturb the prompt chunks prior to generation by shuffling their sentences, replacing named entities, numbers, and dates with generic placeholders, or applying both (see \cref{fig:decode}b and Appendix \cref{tab:olmo-mask}). OLMo-2's hidden states consistently outperform both text retrievers across all perturbations and query types. Notably, sentence shuffling has minimal impact on any method. While masking entities reduces prompt-based source recovery uniformly across all three approaches, it disproportionately degrades generation-based queries for the text retrievers, cutting their already low recovery rates by more than half (drop from 12\% to 3\% in the BM25 case). In contrast, OLMo-2's hidden states prove highly resilient in both \emph{prompt} and \emph{prompt + generation} queries. We conjecture this is because lexical rankers rely heavily on rare, distinctive terms like names and numbers~\citep{sparckjones1972,robertson2009}, and the robustness of OLMo-2's hidden states implies that they capture deeper structural and stylistic properties of the source document—akin to how stylometry identifies authorship~\citep{stamatatos2009}—rather than merely memorizing specific facts or rare vocabulary.

\begin{figure}
    \centering
    \includegraphics[width=0.99\linewidth]{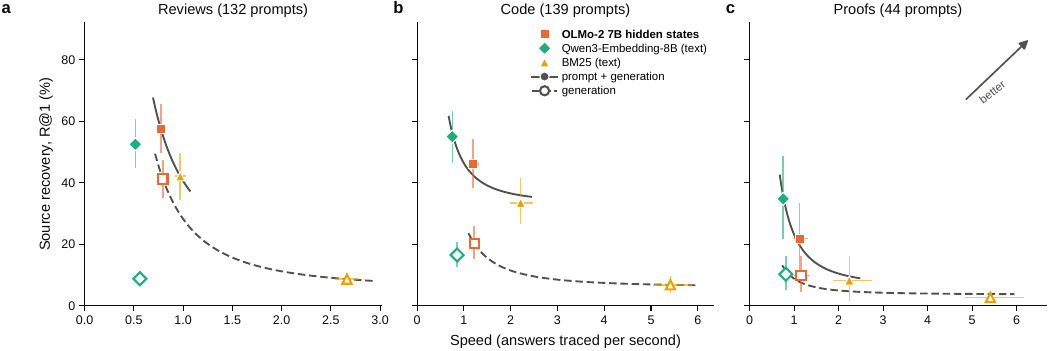}
   \caption{\textbf{OLMo-2's hidden states trace generated sentences with a favorable accuracy-speed trade-off.}
OLMo-2 7B generates responses to requests for a review (\textbf{a}), a code function (\textbf{b}), and a mathematical proof (\textbf{c}), each corresponding to a known ground-truth source document. Each generated sentence is traced concurrently using OLMo-2's final-layer hidden states, as well as by Qwen3-Embedding-8B and BM25 operating on the surface text. The $x$-axis denotes tracing throughput (answers processed per second), excluding the text generation overhead. 
Error bars represent 95\% bootstrap confidence intervals across prompts. Curves denote the Pareto frontiers for each query type, fitted via $A - B\cdot (\text{speed}^{C}-1)/C$ on frontier points, with the arrow in \textbf{c} indicating the direction of optimal performance.}
\label{fig:domain}

\end{figure}

\paragraph{Tracing the model's answer to a general request.}
In practice, language models are typically prompted with general user requests rather than verbatim excerpts of their training data. To reflect this case, we construct prompts (see Appendix \cref{fig:olmo-prompts}) designed such that the correct source is a single, uniquely identifiable document among the one million sampled documents. We evaluate across three domains, which vary in whether their sources are distinguished primarily by style or by semantic content. For \emph{reviews}, we prompt OLMo-2 7B to review a specific work (e.g., a film or book) ``as it would appear in'' a specified outlet (e.g., \emph{The New Yorker}), targeting the outlet's actual article as the source. For \emph{code}, the model is asked to implement a function described solely by its behavior while adopting the coding conventions of a specified project (e.g., the Linux kernel), targeting the project's source file. For \emph{proofs}, the model is prompted to prove an undergraduate-level mathematical result from a particular site (e.g., a university's course webpage), targeting the proof source from the specified webpage. Each prompt is appended with the beginning of an answer generated by a more advanced model, which OLMo-2 7B then completes. We evaluate both the accuracy and the computational latency of each method in tracing these generated sentences (see \cref{fig:domain}).

Across all domains and query types, the three retrieval methods exhibit a clear speed-accuracy trade-off, with the Pareto frontier of the \emph{prompt + generation} queries consistently dominating that of the \emph{generation} queries. Notably, OLMo-2's hidden states are strictly faster than Qwen3-Embedding-8B in every scenario. This is because they are naturally materialized during text generation, tracing a sentence requires only an index search. In contrast, Qwen3 necessitates an additional forward pass through a separate 8-billion-parameter model. While BM25 is the fastest method overall, it suffers from substantially lower accuracy on generated sentences. For source inversion on generated sentences alone, OLMo-2's hidden states consistently lie on the Pareto frontier across all three domains (see dotted line in \cref{fig:domain}). After we consider both prompt information and fuse it into \emph{prompt + generation} queries (see solid line in \cref{fig:domain}), OLMo-2's hidden states achieve the highest accuracy in finding the source of reviews and also stay above the Pareto frontier on code.    
For proofs, however, Qwen3 achieves significantly higher accuracy, widening the performance gap; nevertheless, OLMo-2's hidden states retain their position on the Pareto frontier because of their speed advantage.

We attribute this performance ordering to the distinguishing characteristics of the source documents within each domain. A review differs from other reviews of the same work primarily through the stylistic voice of its outlet—signals well-established in stylometric authorship attribution~\citep{stamatatos2009}. Similarly, a code implementation differs from functionally equivalent scripts via project-specific formatting and conventions. Conversely, a mathematical proof is largely determined by the underlying theorem it establishes, and its semantic content is usually unique to its original publication. Consequently, for proofs, the prompt alone is often sufficient to identify the source paper when processed by Qwen3 or BM25 (see \cref{fig:domain}c), as the restated theorem heavily overlaps with the paper's core content and specialized terminology. In contrast, OLMo-2's hidden states strongly encode syntactic form and stylistic nuance that are not needed for these inferences. While this makes them highly effective at disambiguating sources that share similar semantic content but varying styles, they extract less marginal utility from the purely content-driven prompts characteristic of mathematical proofs.

\section{Results for Genome-scale Language  Models: GenSLMs}
\label{sec:results-genslm}



\begin{figure}[t]
    \centering
    \includegraphics[width=0.99\linewidth]{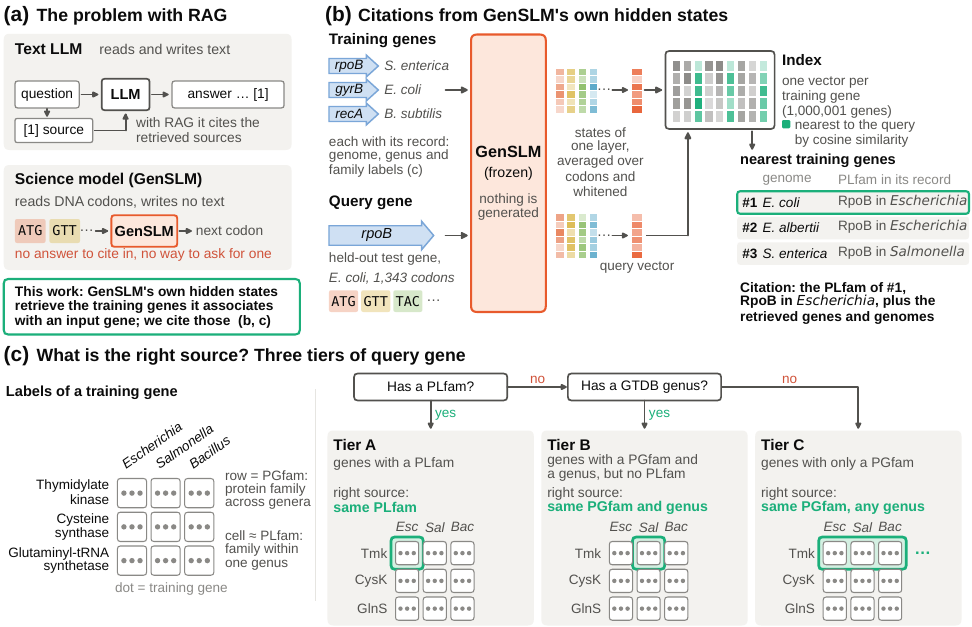}
    \caption{\textbf{Biological source attribution with GenSLM.}
    \textbf{a.} Text-based models can, to a degree, cite sources using techniques such as RAG. GenSLM models operate only on genes and hence lack this capability.
    \textbf{b.} We compute and store an index of each layer's embeddings for every training gene, averaged over codons and whitened. For a query gene, we compute the same, then find the closest training gene(s) by cosine distance.
    \textbf{c.} Different genes may have different kinds of labels. PLfam is the most fine-grained. For genes without a PLfam label, we use the PGfam and a genus label from GTDB when available.
}
    \label{fig:genslm-thumbnail}
\end{figure}

We now show that source inversion works beyond language generation and can attribute sequence information in biology. We apply the approach to genome-scale language models (GenSLMs)~\citep{zvyagin2023}. These GPT-NeoX-class transformer models are trained autoregressively to predict the next codon (a three-nucleotide unit denoting an amino acid) in prokaryotic gene sequences.

There is no clear way to use RAG-based methods to attribute sources in this setting. GenSLMs do not interact with text, so they cannot retrieve or cite sources. Including source information in the response to the prompt would require a complete retraining of the model and a novel output format that mixes the scientific output channel with the source information channel. Our approach to source inversion only uses the model's hidden states, and hence applies easily in this situation. 

We use GenSLM checkpoints containing 25 million (25M), 250 million (250M), and 2.5 billion (2.5B) parameters, all trained on the same corpus from the Bacterial and Viral Bioinformatics Resource Center (BV-BRC)~\citep{bvbrc}. The released training corpus contains 88,701,748 gene sequences and the test corpus contains 11,087,798 sequences. We use GenSLMs that have not undergone any fine-tuning.

Unlike a text document, a biological sequence does not always have a unique or scientifically meaningful source record. The same gene or encoded protein can occur in multiple genomes and related organisms. We therefore evaluate source inversion using biologically meaningful source labels at multiple levels of specificity. Our most specific primary label is the \emph{PATRIC local family} (PLfam), a BV-BRC protein-family annotation that combines protein-family membership with genus-level context. Approximately 77.5\% of genes in the training set have a PLfam annotation. 

For genes without a PLfam annotation, we use coarser biological targets. The \emph{PATRIC global family} (PGfam) groups related proteins across genera and therefore provides a broader protein-family label. These are understood to represent protein families that have the same function and would be important to understand when interpreting a prediction from the model. Where available, we additionally use genus assignments obtained through the Genome Taxonomy Database (GTDB)~\citep{parks2026gtdb}. Thus, depending on annotation availability, source inversion is evaluated at three levels of granularity: genus-specific protein family (PLfam, Tier A), taxonomic genus and cross-genus protein family simultaneously if a sequence can be identified by GTDB (Tier B), and cross-genus protein family (PGfam, Tier C) if a sequence has neither a PLfam nor a GTDB genus label. 
This hierarchical formulation (see~\cref{fig:genslm-thumbnail}c) allows us to ask which biologically meaningful relationships are preserved in GenSLM's internal representations. We defer the details of this hierarchy to Appendix~\cref{app:genslm-data}. The experimental setup is illustrated in~\cref{fig:genslm-thumbnail}.

\paragraph{Tracing the source of known genes.}
For each of 10,000 held-out genes from GenSLM's test corpus, we find the closest gene (according to the methodology of~\cref{fig:genslm-thumbnail}) from a stratified sample of one million training genes and cite its PLfam as the query gene's source. For a stronger alternative, we retrieve the 100 closest genes as above, then find the closest from among them using MaxSim to compare at the token level~\cite{khattab2020}.

As a baseline, instead of describing a gene by GenSLM's embeddings, we use its \emph{codon composition}: a 64-dimensional vector containing the frequencies of each codon, which is known to be an effective signature for a gene's organism of origin \cite{grantham1980codon}.

\begin{figure}[tbp]
\centering
\includegraphics[width=0.9\linewidth]{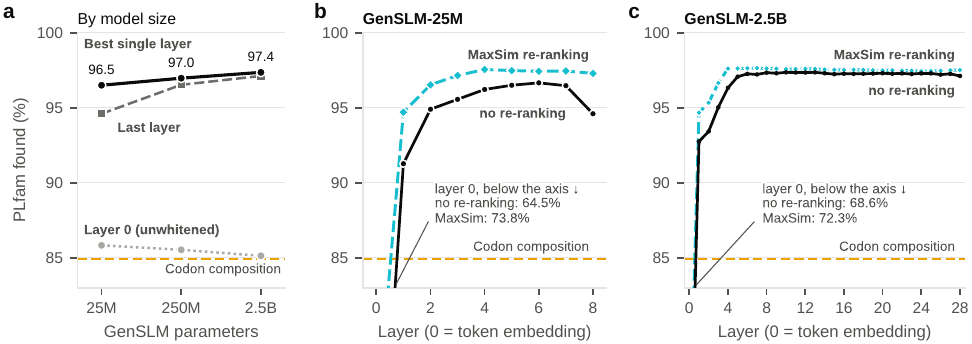}
\caption{\textbf{GenSLM source inversion works better than codon composition, more so as the model gets larger.} 
\textbf{a.} Accuracy versus model size, at the token embedding (layer 0), the best single layer, and the last layer: 96.5\%, 97.0\% and 97.4\% at the best layers of GenSLM-25M, -250M and -2.5B, respectively. Whitening was found to substantially worsen results for layer 0 (only), so the layer 0 performance here is using non-whitened embeddings.
\textbf{b, c.} Accuracy versus layer for GenSLM-25M and -2.5B (layer 0 unwhitened, as before). The solid line denotes performance when picking the closest match by cosine distance; the dashed line is when picking the 100 closest matches, then re-ranking with MaxSim. This raises GenSLM-25M's accuracy from 96.5\% to 97.5\% and GenSLM-2.5B's from 97.3\% to 97.6\% at their respective best layers.
}

\label{fig:genslm-intro-size}
\end{figure}

Results of this comparison are shown in~\cref{fig:genslm-intro-size}. The codon composition baseline achieves 84.9\% accuracy; all GenSLM models substantially outperform this. Performance improves somewhat with model size. MaxSim re-ranking is helpful everywhere except for the early layers and is much more so for the smaller model. 

\begin{figure}[t]
    \centering
    \includegraphics[width=0.9\linewidth]{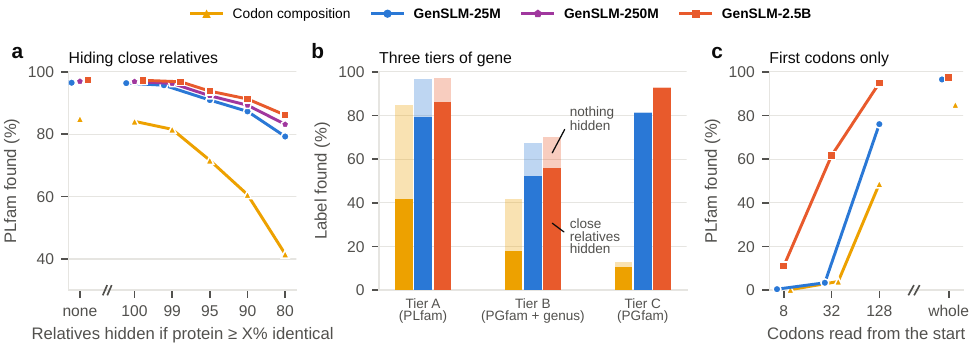}
    \caption{\textbf{Larger GenSLMs can do more with less information.} The same search as~\cref{fig:genslm-intro-size}, using the respective best layer of each GenSLM model. \textbf{a.} PLfam genes, hiding training genes that are at least $x$\% identical to the query, for varying $x$. A query counts only if its PLfam still has a member below the cutoff in the stratified 1M-gene sample. At the 80\% mark, codon composition finds 42\%, while GenSLMs achieve 79\%, 83\% and 86\% (25M, 250M, 2.5B, respectively).
    \textbf{b.} A similar test on the three kinds of gene from~\cref{fig:genslm-thumbnail}c, each with the corresponding label. On genes without a PLfam, codon composition falls far behind: with close relatives hidden, it finds the PGfam and genus of 18\% of genes with a genus label (GenSLM 52--56\%) and the PGfam of only 11\% of PGfam-only genes, against 81\% and 91\% for GenSLM-25M and -2.5B.
    \textbf{c.} PLfam genes with no sequences hidden, reading only the first 8, 32 or 128 codons of each gene, while the index still consists of averages over whole genes: from 32 codons GenSLM-2.5B already finds 62\%, GenSLM-25M and codon composition at most 4\% (GenSLM-250M: 9\%); from 128 codons, 95\% against 76\% (GenSLM-25M) and 49\% (codon composition).
    }
    \label{fig:genslm-intro-hard}
\end{figure}

\paragraph{Robustness to hard queries.}
A potential explanation for high family-recovery accuracy is that genomic corpora contain many nearly identical or highly homologous sequences, allowing source inversion to succeed primarily through near-copy matching. We therefore performed a progressively harder control in which, for each query, candidate genes whose encoded proteins exceeded a specified sequence-identity threshold were removed from the retrieved candidate list. Thresholds ranged from 100\% identity down to 80\% (\cref{fig:genslm-intro-hard}a,b). We define protein identity between two genes as
\[
\texttt{protein-identity}(x, y) =
1-\frac{\texttt{edit-distance}(x,y)}
{\max\{\texttt{length}(x),\texttt{length}(y)\}}.
\]

At the 80\% identity cutoff, 68.2\% of queries retained at least one same-family candidate in the collection. Among these harder queries, mean-pooled GenSLM-2.5B representations recovered the correct PLfam for 86\%, while codon-composition retrieval achieved only 42\%. Thus, the family-level signal in GenSLM representations cannot be explained solely by retrieval of near-identical proteins or by simple codon usage. The persistence of recovery after close homologs are removed indicates that contextual GenSLM representations encode broader protein-family structure. Token-level MaxSim provides an effective second-stage refinement when the closest available family members are more evolutionarily distant.

Another way of making the problem harder is to restrict the length of the sequence. If we only use a small number of codons from the query (the first 8, 32, or 128), there is less information available to identify a source (Figure~\ref{fig:genslm-intro-hard}c). Here, all models suffer when only 8 codons are available, but once we can use 32, there is a clear effect: GenSLM-2.5B achieves 54\% accuracy, while GenSLM-25M and the codon composition baseline remain at 4 and 5\% respectively. These results provide strong evidence that for harder source attribution instances, larger models become more advantageous.

\paragraph{Biological interpretation.}
Genes are frequently conserved across genomes, transferred between organisms, or represented by multiple closely related sequences, making provenance in this context difficult to define. The GenSLM experiments distinguish several related but different notions of biological provenance. Exact or near-exact protein retrieval reflects sequence-level similarity, PLfam recovery measures genus-specific protein-family structure, PGfam recovery measures broader protein-family structure across genera, and genus recovery measures taxonomic information. A successful PLfam or PGfam retrieval does not imply that the nearest indexed gene is the unique organismal origin of the query (indeed, such a unique origin may not exist). Rather, it finds training gene(s) that have a defined and meaningful biological relationship with the query.

Results on the different tiers (\cref{fig:genslm-intro-size}b) show that Tier B sequences are substantially harder for the GenSLM models to attribute. We hypothesize that this is an artifact of labeling: if a sequence does not have a PLfam label, its genus of origin is less likely to be possible to identify. A gene that encodes a protein serving a common biological function is likely to appear in many different genera, so we should not expect to attribute it to a particular genus. Such genes should mostly be in Tier C, but it seems that GTDB takes a broader definition of `genus' than BV-BRC (otherwise, there wouldn't be any Tier B sequences). Hence, the fact that there is no PLfam label could itself be a signal that the source attribution problem is harder (since the genus is harder to define).

\section{General methods}\label{sec:methods}

While we have described our methods at a high level in both OLMo-2 and GenSLMs, we now provide additional details of the methods. Our source inversion method ranks candidate sources using the internal representations or hidden states of a frozen language model.
A query may be a supplied sequence or a continuation produced by the model; in either case, the query and candidate records are represented using the same model.
This common formulation applies to our text and genomic experiments.
The methods below specify how these representations are constructed, transformed, compared, and stored. For clarity, we let $x$ be the general raw token sequence, and let $q$ be the query sequence and $c$ be the candidate document or record sequence throughout this section.

\subsection{Pooled representations and indexing}\label{sec:methods-overview}
For a token sequence $x$, let $h_{\ell,t}(x)\in\mathbb{R}^{d}$ denote the hidden state at layer $\ell$ and position $t$, where $\ell=0$ represents the initial token embeddings. We derive the sequence-level representation $z_\ell(x)$ via mean pooling:\begin{equation}\label{eq:pooling}z_\ell(x)=\frac{1}{|M_x|}\sum_{t\in M_x}h_{\ell,t}(x),\end{equation}where $M_x$ denotes the set of token indices, excluding padding and special tokens. Averaging representations across all positions can mitigate the strong next-token prediction bias inherent to the final token, a technique that has become standard practice for deriving text embeddings from decoder-only models~\citep{muennighoff2022sgpt,behnamghader2024llm2vec}. The baseline similarity between a query $q$ and a candidate record $c$ is computed using exact cosine similarity:\begin{equation}\label{eq:source-cosine}s_\ell(q,c)=\frac{z_\ell(q)^T z_\ell(c)}{\|z_\ell(q)\|_2 \cdot \|z_\ell(c)\|_2}.
\end{equation}
We encode each candidate record offline, pairing its pooled vector with a source identifier to construct the search index. For a document source $s$ comprising a set of indexed chunks $\mathcal{P}_s$, we aggregate chunk-level scores to compute the final document score. Guided by validation performance, we employ either the \textit{maximum chunk score}, $S_\ell(q,s)=\max_{c\in\mathcal{P}_s}s_\ell(q,c)$, or the \textit{mean chunk score}, $\bar S_\ell(q,s)=1/\vert{}\mathcal{P}_s\vert{}\sum_{c\in\mathcal{P}_s}s_\ell(q,c)$. 

\subsection{Representation preprocessing}\label{sec:methods-preprocessing}
While mean pooling provides a unified vector representation for any text span, computing distance metrics directly on these raw vectors yields sub-optimal retrieval performance. This is because raw hidden states in language models typically suffer from a few outlier dimensions with exceptionally large magnitudes, rendering standard cosine similarity largely uninformative~\citep{ethayarajh2019contextual,timkey2021rogue,sun2024massive}. To mitigate this, we compare three major preprocessing choices for the pooled representations: no transformation (raw cosine), $z$-score standardization, and PCA whitening. The transformation is fitted separately at each layer using only the indexed representations and is applied identically to the queries:
\begin{equation}\label{eq:source-whitening}
 e_\ell(x)=
 \frac{A_\ell\bigl(z_\ell(x)-\mu_\ell\bigr)}
 {\left\|A_\ell\bigl(z_\ell(x)-\mu_\ell\bigr)\right\|_2},
 \qquad
 s_\ell(q,c)=e_\ell(q)^T e_\ell(c).
\end{equation}
Under this formulation, raw cosine sets $\mu_\ell=0$ and $A_\ell=I$. For $z$-score standardization, $\mu_\ell$ is the index mean and $A_\ell = \text{diag}(\sigma_\ell)^{-1}$, where $\sigma_\ell$ is the index standard deviation. For PCA whitening, we set $A_\ell=\Lambda_{\ell,r}^{-1/2}U_{\ell,r}^T$, where $U_{\ell,r}$ contains the retained leading eigenvectors of the index covariance matrix and $\Lambda_{\ell,r}$ contains their corresponding positive eigenvalues. By decorrelating the features and projecting them into a more isotropic space, PCA whitening has been shown to significantly improve the retrieval performance of dense text representations~\citep{su2021whitening}. Empirically, we adopt the maximum chunk score combined with PCA whitening for source inversion in TimeCapsuleLLM (Appendix~\cref{app:time_cap}) and GenSLMs (Appendix~\cref{app:genslm}), whereas we utilize the mean chunk score with $z$-score standardization for OLMo-2 (Appendix~\cref{app:olmo-methods}).



\subsection{Token-level comparison}\label{sec:methods-maxsim}

Although simple cosine similarity in \cref{eq:source-cosine} and \cref{eq:source-whitening} enables highly efficient first-stage retrieval over millions of candidates, condensing an entire sequence into a single vector by mean pooling creates an inherent information bottleneck, often obscuring fine-grained lexical and structural nuances. To recover these localized semantic alignments, we adopt a retrieve-and-rerank paradigm. Specifically, we apply a late-interaction mechanism, popularized by ColBERT~\citep{khattab2020}, to re-rank the top-$K$ candidates retrieved by the pooled cosine similarity in \cref{eq:source-cosine} or \cref{eq:source-whitening}. By computing the MaxSim operator over individual token states, we retain detailed token-level distinctions that pooling otherwise destroys.

Let $q_i$ and $c_j$ denote the unit-normalized token embeddings for a query $q$ and a candidate chunk $c$, with valid sequence lengths $L_q$ and $L_c$, respectively. The symmetric MaxSim score is defined as:
\begin{equation}\label{eq:maxsim}
 s_{\mathrm{MaxSim}}(q,c)=\frac12\biggl[
 \frac{1}{L_q}\sum_{i=1}^{L_q}
   \max_{1\leq j\leq L_c}q_i^T c_j
 +
 \frac{1}{L_c}\sum_{j=1}^{L_c}
   \max_{1\leq i\leq L_q}q_j^T c_i
 \biggr].
\end{equation}
In this formulation, each token in a given sequence identifies its maximum similarity counterpart in the opposing sequence, and these similarities are averaged symmetrically across both directions. For sources comprising multiple chunks, we represent the document using its maximum chunk score. Because MaxSim evaluates all pairwise token interactions, its computational cost is $O(L_q L_c d)$ per document pair for a hidden dimension $d$, compared to just $O(d)$ for pooled cosine similarity. This quadratic sequence-length complexity requires caching the unpooled token states and dictates MaxSim's use strictly as a second-stage re-ranker rather than for exhaustive index search.


\subsection{Index quantization}\label{sec:methods-quantization}

Scaling dense retrieval to millions of corpus indices introduces substantial memory and I/O bandwidth bottlenecks. To mitigate these hardware constraints without severely degrading retrieval fidelity, we employ scalar quantization~\citep{johnson2019billion}. For the large-scale GenSLMs and OLMo-2 indices, we compress the pooled index vectors into an 8-bit floating-point format (FP8, specifically E5M2). During the scoring phase, these vectors are dynamically upcast to 16- or 32-bit precision. For the OLMo-2 online experiments with general requests, rather than caching the final whitened representations, we store the raw, untransformed embeddings $z_\ell(x)$ in FP16 alongside the global scaling matrix $A_\ell$ and offset vector $\mu_\ell$ defined in \cref{eq:source-whitening}. Similarly, for GenSLMs, the unpooled individual token states required for the memory-intensive MaxSim re-ranking are also quantized and stored as 8-bit integers. While this scalar quantization enables tractable large-scale source inversion, the integration of advanced vector compression methods adapted for late-interaction retrieval, such as Product Quantization (PQ)~\citep{jegou2010product} or the binarized residual quantization utilized in ColBERTv2~\citep{santhanam2022colbertv2}, remains a promising direction for future investigation as we scale up to billions or even trillions of sources.

\section{Related work}
A growing area of research aims to make the outputs from language models \emph{attributable}, i.e., able to link their outputs to identifiable sources a human can inspect. Here ``source'' may have multiple meanings. It could be external evidence (e.g., a retrieved passage) shown alongside the output. Or it could be the training data from which the model acquired the relevant knowledge. We focus on the latter definition.

\paragraph{Existing overviews.}
We start with a few existing overviews that provide taxonomies and definitions for clarifying differences. For example, \citet{li2023survey} require attributions to be \emph{comprehensive} (every claim cited) and \emph{sufficient} (every citation supports its claim). They group systems into direct generation, retrieve-then-answer, and post-hoc citation, and note risks such as over-citation, privacy leakage, and source bias. In this context, our methods are post-hoc citation, although it isn't clear source inversion fits this taxonomy since we use internal states. Another overview, \citet{pang2025sourcing}, suggests tracing outputs to the producing model, its internal structure, its training data, or external corpora, and distinguishes \emph{prior-based} methods, which embed traceability during training, from \emph{posterior-based} methods, which infer provenance afterward. The former are verifiable by design but must be built in; the latter apply to any existing model.

\paragraph{Attribution to external evidence.}
AttributionBench~\citep{li2024attributionbench} is a verification benchmark that evaluates if a citation generated by a language model actually supports the underlying claim. This type of claim-level verification remains hard. A fine-tuned GPT-3.5 reaches only about 80\% macro-F1~\citep{li2024attributionbench}. We were unable to directly use AttributionBench because we sought to attribute results back to the training data, rather than where the model's output claimed they arose. Moreover, this evaluates the claim, which could cite information outside the training corpus. 


\paragraph{Intrinsic source citation.}
Retrieved evidence need not be what the model relied on and cannot account for information contained within the model's parameters itself. \citet{khalifa2024source} instead train the model to cite pretraining documents it learned from. The authors introduce \emph{source-aware training}, a prior-based method that injects document identifiers into the pretraining corpus and instruction-tunes the model to cite them. 

\paragraph{Training data attribution.}
\emph{Training data attribution} (TDA) estimates each training example's contribution to an output and is relevant to our work. \citet{hammoudeh2024training} contrast accurate but expensive retraining-based methods (e.g., leave-one-out, Shapley values) with efficient gradient-based estimators (e.g., influence functions, TracIn) whose assumptions often do not hold in deep networks. TRAK~\citep{park2023trak} uses a kernel approximation with random projections to match methods that require thousands of retrained models. On fact tracing, TRAK trails BM25, yet removing its selected examples hurts fact recall more than removing BM25's, suggesting that lexical benchmarks fail to accurately measure influence. \citet{grosse2023studying} scale influence functions to 52B parameters with EK-FAC. DataInf~\citep{kwon2024datainf} gives a closed-form approximation suited to LoRA fine-tuning but not to pretraining data. Finally, a cheaper alternative matches outputs against the training corpus directly: for LLM-generated code, \citet{gurioli2026efficient} retrieve candidates by vector search with a contrastively trained encoder and re-rank them with Winnowing fingerprints, matching or exceeding exhaustive fingerprinting at logarithmic query cost, but only when the training data is accessible. This last study is closely related to our approaches, although it operates at a text level producing a new vector embedding instead of in terms of hidden states from the code generating model. 

\paragraph{Evaluating training data attribution.}
DATE-LM~\citep{jiao2025datelm} shows that earlier factual-attribution benchmarks were confounded by lexical overlap. Once the overlap is removed, TDA methods outperform retrieval baselines, though no method dominates across tasks and simple baselines remain competitive elsewhere, corroborating the concerns of \citet{park2023trak}. This research mirrors our findings that retrieval baselines offer compelling information. 



\section{Theory}
\label{sec:methods-theory}
Source inversion need not be possible in general: if a language model operates on and outputs a very short sequence (or even just a single token), one should not expect to find a precise source. In general, for an instance with $k$ sources and an observed sequence of $T$ tokens from a vocabulary of size $V$, one would expect the problem to become harder as $k$ increases and easier as $T$ or $V$ increases.

In this section, we develop some basic theory to quantify (under a highly simplified model) the relationships between these quantities. This gives a \textit{scaling law} that we use to set reasonable goals for when source inversion should be possible. The goal is not to make a realistic model for how LLMs output text from sources, and we do not focus heavily on making our model accurate to reality here. Prior work \cite{seroussi2009deinterleaving,skean2025layer} has dealt successfully with more intricate models (e.g., hidden Markov models); we leave this as a potentially promising future direction.

\subsection{A simple Markov model}
We focus on language models generating text by \textit{next-token prediction}; that is, the model chooses the next token from some distribution, based on the text that has already been written. The simplest such scheme is a first-order Markov chain, where the next token depends only on the current one. Precisely, we consider a Markov chain that outputs a fixed permutation of tokens, except that at any step, it may instead jump to a random point in the permutation and continue from there. Formally, we define the problem as follows.

\begin{definition}
  Given a permutation $\sigma$ of $\mathcal{V}$ (the tokens), we define a \emph{source} to be a Markov chain whose state space is $\mathcal{V}$ and which, at each step,
  \begin{itemize}
    \item proceeds from $s$ to $\sigma(s)$ with probability $\alpha$, or
    \item jumps to a uniform random state in $\mathcal{V}$ with probability $1 - \alpha$.
  \end{itemize}
\end{definition}
With this, we can define our problem. We assume that the model is producing output entirely from a single source, and our goal is to identify which one.
\begin{problem}
  \label{prob:markov_sources}
  Suppose we are given $k$ sources defined by distinct (known) permutations $\sigma_i$, $i \in [k] = \{1, \dots, k\}$. We select an unknown source index $i^* \sim \mathrm{Unif}[k]$ and a start state $s_0\sim\mathrm{Unif}(\mathcal{V})$, and we observe the first $T$ states that the chain reaches. Given this sequence $S = \{s_t\}_{t=1}^T$ of states, the goal is to identify the source index $i^*$.
\end{problem}

Our result will be stated in terms of the average \textit{Hamming distance} between two sources, defined as
\[
\bar \rho = \textrm{mean}\left(\left\{\rho_{ij}\right\}_{i,j}\right),\quad\textrm{where }\rho_{ij} = \frac 1 {|\mathcal{V}|}\left|\left\{s \in \mathcal{V} : \sigma_i(s) \ne \sigma_j(s)\right\}\right|.
\]
A large value of $\bar \rho$ means that the sources are, on average, well-separated from one another. Below, we see that this makes the source inversion problem easier.

\subsection{Information-Theoretic Lower Bound}
Intuitively, identifying a source from among $k$ possibilities requires $\log k$ bits of information on average. For each observed term in the sequence, we may expect to obtain information in the following way:
\begin{itemize}
  \item On its own, an observed term carries $\log |\mathcal{V}|$ bits.
  \item If a jump occurred, we obtain no information. Hence, the amount of information per step must be multiplied by $\alpha$.
  \item If the step taken is possible under multiple different permutations, we obtain no information to distinguish between them. Hence, the \emph{average} amount of information per step must be multiplied by $\bar \rho$.
\end{itemize}
From the above, one would expect that a sequence of $T$ terms carries $\alpha \bar \rho T\log |\mathcal{V}|$ bits of information on average, and hence identifying a source should not be (consistently) possible if
\begin{equation}
\label{eq:lb-informal}
\log k \gg \alpha \bar \rho T \log |\mathcal{V}|.
\end{equation}
The following theorem is a rigorous statement of this result. It says that if the above inequality holds (that is, if $\log k$ is too large, relative to $T$ and $|\mathcal{V}|$), then \textit{no algorithm} can consistently succeed. The proof is deferred to Appendix~\ref{app:theory}.
\begin{theorem}
\label{thm:lower_bound}
  Let $\psi$ be any algorithm for Problem~\ref{prob:markov_sources} with access to all possible sources $\sigma_i$ that, given the sequence $S$, produces an estimate $\hat\i = \psi(S)$ for the index $i^*$. For any $\varepsilon > 0$, if
  \[
    \log k \ge \frac{1}{\varepsilon}\left((T-1)\alpha \bar \rho \log \left( 1 + \frac {|\mathcal{V}| \alpha}{1-\alpha} \right) + \log 2\right) \sim \frac{T \alpha \bar \rho \log|\mathcal{V}|}{\varepsilon},
  \]
  then $P(i^* \ne \hat \i) \ge 1 - \varepsilon$.
\end{theorem}
Rearranging (\ref{eq:lb-informal}) gives an impossibility threshold
\[
T \ll \frac {\log k} {\alpha \bar \rho \log |\mathcal{V}|}.
\]
This is a promising result: the bound on $T$ grows only logarithmically in the number of sources $k$.\footnote{In fact, standard calculations show that the lower bound (\ref{eq:lb-informal}) is nearly tight: the maximum-likelihood estimator for Problem~\ref{prob:markov_sources} achieves it up to logarithmic factors.} Even for models with billions or trillions of training sources, this means we should still expect source inversion to be possible on sequences of reasonable length.

\section{Discussion}\label{sec:discussion}

The idea of source inversion is closely related to, but distinct from, a few other lines of inquiry. In particular, our focus is on using the hidden states of the model to guide retrieval efforts. This alone distinguishes it from many other efforts. One possible critique is that we are not identifying \emph{how} a model knows something, which is what influence functions and related computations do. We draw an analogy with how we often attribute statements in technical documents. We may learn a fact in multiple places, yet the citation we likely choose to use is the closest to the context in which we are using the reference. The existence and knowledge of some of these sources may be the result of an intermediate paper or talk. Hence, the causal attribution (i.e. \emph{how} it is known) would focus on the intermediary whereas our focus is on the \emph{what} part. 

We note that this technique is, in principle, easy to scale to massive corpora of training data. Vector search databases and approximate nearest neighbors would likely suffice for large scale deployments, especially when combined with reranking as we did with the MaxSim strategies. Finding the right granularity of statement to use for these types of inversion queries remains an open investigation.  

More importantly, our work has bearing on questions of the copyright of information used in training data. If particular copyrighted training passages are implicated in a model response, what does this require those deploying and using the output of the model to acknowledge? 




\paragraph{Acknowledgments and funding}
The project is supported by the U.S. Department of Energy Genesis Mission, Phase 1, award DE-SC0026702. It is also supported in part by DOE award DE-SC0023162. This research used resources of the Argonne Leadership
Computing Facility, a U.S. Department of Energy Office
of Science user facility operated under Contract No.
DE-AC02-06CH11357. 



\begingroup
\small
\raggedright
\bibliographystyle{plainnat}
\bibliography{references}
\endgroup
\clearpage
\appendix

\begin{center}
    {\large \bf Appendix}
    \vspace{1em}
\end{center}

\addtocontents{toc}{\protect\setcounter{tocdepth}{2}}
\tableofcontents
\bigskip
\newpage
\input{appendix-experiments-timecapsule}

\clearpage
\input{appendix-experiments-olmo}

\clearpage
\input{appendix-experiments-genslm}
\clearpage
\input{appendix-theory}

\end{document}

%% file: command.tex
\def\eqref#1{equation~\ref{#1}}

\def\1{\bm{1}}

\DeclareMathAlphabet{\mathsfit}{\encodingdefault}{\sfdefault}{m}{sl}
\SetMathAlphabet{\mathsfit}{bold}{\encodingdefault}{\sfdefault}{bx}{n}

\newcommand{\slot}[1]{\textlangle\textit{#1}\textrangle}

\newtcolorbox{promptbox}[2][]{enhanced, colback=black!2, colframe=black!45, colbacktitle=black!10, coltitle=black,
 boxrule=0.4pt, arc=1pt, left=4pt, right=4pt, top=2pt, bottom=2pt, toptitle=1pt, bottomtitle=1pt,
 fonttitle=\small\bfseries, fontupper=\small, fontlower=\small, segmentation style={dashed, black!45},
 title={#2}, #1}

%% file: appendix-experiments-timecapsule.tex
\section{Supplementary material for TimeCapsuleLLM}
\label{app:time_cap}

\subsection{Methods}
\label{app:timecap_method}
\paragraph{Model and corpus.}
TimeCapsuleLLM v2 is a 1.2-billion-parameter decoder (Llama architecture, 22 transformer blocks, hidden size 2,048) trained from scratch on 112\,GB of London texts from 1800 to 1875 for about half an epoch.
We chose this model as a small example because it is open source with publicly available data.
The candidate sources are the 8,660 Internet Archive items listed in the model's released list of source identifiers, whose full texts we downloaded (234 items were skipped due to inability to download or were less than 2000 characters. 
This reduced the actual 8,894 to the 8,660 noted here).
Note that not every listed item is in the released training data.
An exact search for 24 thirteen-token fingerprints per item in the released training set found none for 442 items and at least half for 7,077.
On the cleaned pool, the absent books are recovered as often as the present books.

Many of the 8,660 documents are not books, and many books contain long stretches that are not prose (indexes, table of contents, etc.), so we restricted the candidates in three ways.
First, we removed all items with less than 3,072 tokens of text, periodical volumes, single journal papers, and front or back matter (identified from each item's identifier and title), giving a remaining total of 6,686 books.
Second, we removed passages that are not running text.
A 256-token passage was labelled non-text if fewer than 60\% of its non-space characters are letters, if it has more than 0.15 numbers per word (catches indexes and tables), or if it contains at least four bookseller's terms such as ``cloth'', ``8vo'' or ``just published'' (catches publishers' catalogues). 
A longer passage is kept only if all its 256-token parts are kept, and incomplete passages are also discarded.
Third, because several books are present in more than one scan or edition, we de-duplicated by comparing every pair of books by the fraction of shared five-word shingles.
We group pairs where at least half of the smaller book's shingles occur in the larger and the smaller book is at least 70\% of the larger's length.
We kept the copy with the most running text, removing a total of 286 books.
Of the remaining 6,400 books, 6,395 keep at least one query and one index passage after the split.
All TimeCapsuleLLM results are on this cleaned pool, utilizing TimeCapsuleLLM's tokenizer.
The 512- and 1024-token results follow the same procedure on their 6,374 and 6,321 respectively kept books, such that we form consecutive, non-overlapping passages of a specified token length and discard any final, incomplete passages.

\paragraph{Passage, split, and book representations.}
Each passage was read by the frozen model, and its states were mean-pooled over all of its tokens at each of the 23 hidden states (embedding layer plus the 22 transformer block layers). 
These were stored in 16-bit precision.
For every book, a random 20\% of its $n$ passages are queries used for testing and the remaining passages are its index passages.
The draw is seeded by the book's identifier, so it does not depend on the other books in the pool.
Note that the split is made before non-text passages are removed, and a book is kept if at least one query and one index passage remain.
At 512 tokens, the random split has 537,646 queries and 2,150,722 index passages over 6,374 books.
For each book, we form a book centroid by taking the mean of all the mean-pooled vectors of its kept index passages, noting that query passages never contribute.
Each query is then compared with every book centroid in an exact search, and books are ranked by cosine similarity. 
We report raw cosine and whitened cosine, where the whitening process is described earlier.

\paragraph{Lexical baselines and metrics.}
To determine what MaxSim gains from the model rather than considering shared words, we re-scored the candidate passages with BM25 and TF-IDF on the model's own tokens (511 per passage).
We then used inverse document frequencies from all 2,150,722 index passages, and since all passages have the same length, BM25's length term is constant. 
The settings for BM25 and TF-IDF were chosen on the 2,000 validation queries. 
Token overlap, the fraction of the query's tokens that appear in the passage, is also reported. 
This is equivalent to MaxSim with an exact 0/1 match. 
Like MaxSim, each book is scored by its best passage.

Recovery is top-$k$ accuracy over query passages, where a source's rank is one plus the number of books scoring strictly higher (ties are not split). 
All 95\% confidence intervals come from 2,000 bootstrap resamples of books, so that the many queries from one book are resampled together. 
Displayed differences between methods are paired over the same queries.

\subsection{Results}\label{app:tc-results}
The candidate sources we consider are those that remain after cleaning, which is 6,374 books in its released source list.
Each book is cut into 256-, 512-, or 1024-token passages, and we primarily focus on the 512-token passages. 
Further, a random 20\% of each book's passages are held out as queries, and the book is indexed
by the centroid of its remaining passages. 
With whitening, an exact search over all books returns the source as the first candidate for 70.7\% of randomly held-out passages, against 40.3\% with raw cosine (each at their respective best layers). 

\begin{figure}[h]
\centering
\includegraphics{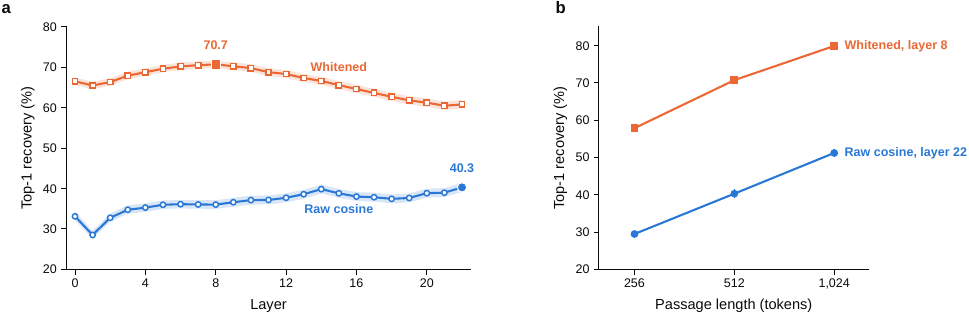}
\caption{\textbf{Whitening nearly doubles top-1 recovery, and longer passages are recovered more often.}
Top-1 recovery of the source book by cosine similarity between a query passage's mean-pooled hidden state and each
book's centroid, over all 6,374 books. Queries are a random 20\% of each book's passages, drawn independently for
every book with a seed fixed by its identifier, before non-text passages are removed.
The remaining passages form the
book's centroid. \textbf{a,} By layer, 512-token passages
(537,646 queries), raw cosine and whitened cosine (full rank, eigenvalue floor), with best layers marked (22 raw, 8 whitened). 
\textbf{b,} By passage length, at those layers, where longer passages lead to better retrieval. Bands and bars: 95\% bootstrap
intervals over books.}
\label{fig:tc-layers}
\end{figure}

Whitening is the largest single effect. It roughly doubles recovery at every passage length, and it moves the best
layer from the last block to an intermediate one (\cref{fig:tc-layers}a). 
Raw cosine improves towards layer 22,
whereas whitened cosine peaks at layer 8 and declines after it; therefore, once the directions shared by all text are
equalized, the most book-specific information sits in the middle of the network.
Longer passages are recovered more often (\cref{fig:tc-layers}b), with whitening from 57.9\% to 70.7\% to 79.9\% and with raw cosine from 29.5\% to 40.3\% to 51.2\% as passages grow from 256 to 512 to 1024 tokens, respectively. 
Longer passages average over more tokens, so its vector carries less passage-specific content and more of what is consistent across
the book; however, with a fixed book, longer passages also mean fewer passages per book, leading to a non-single-variable comparison. 
Because queries are drawn at random, a query's neighboring passages are usually part of its book's centroid, and neighboring text shares names, topics and phrasing.
These numbers then measure
recognition of a book from other passages of the same book, not generalization to unseen parts of it.

\begin{figure}[tbp]
\centering
\includegraphics{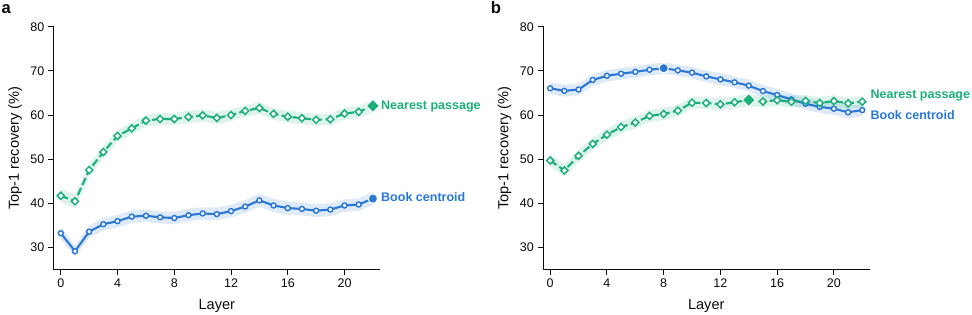}
\caption{\textbf{With whitening, one centroid per book is as good as searching every passage.} Top-1 recovery by layer when books are ranked by their centroid or by their nearest index passage, with raw (\textbf{a}) or whitened (\textbf{b}) vectors.
Shows exact search over 6,374 centroids or
2,150,722 passages, broken up into 512-token passages, and uses 10,000 random queries. Filled markers show best layer. Bands show 95\% bootstrap
intervals over books. Nearest-passage ties are broken by passage order.}
\label{fig:tc-centroid}
\end{figure}

\paragraph{With and without book centroids.}
Each centroid replaces up to thousands of passage vectors with a single one. 
To test what this costs, we also ranked books by their individual index passages, an exact search over all 2,150,722 of them, for 10,000 random queries
(\cref{fig:tc-centroid}). 
With whitening, the centroid is better than the single nearest passage at every layer up to
17, with 70.6\% at layer 8 against at best 63.4\% (layer 14), a difference of $-7.2$ points for the nearest passage.  
For each method, the best layer was chosen on
these queries. 
With raw cosine the order reverses, so the nearest passage (62.1\% at layer 22) is far better than the
centroid (41.0\%, $+21.1$ points). 
Since raw passage cosines are close to one and often tie in the 16-bit
scores, we break ties by passage order.
Averaging raw vectors pulls every centroid towards the direction shared by all text, which whitening removes; therefore, with
whitening, one centroid per book is the more beneficial choice.

\begin{figure}[tbp]
\centering
\includegraphics{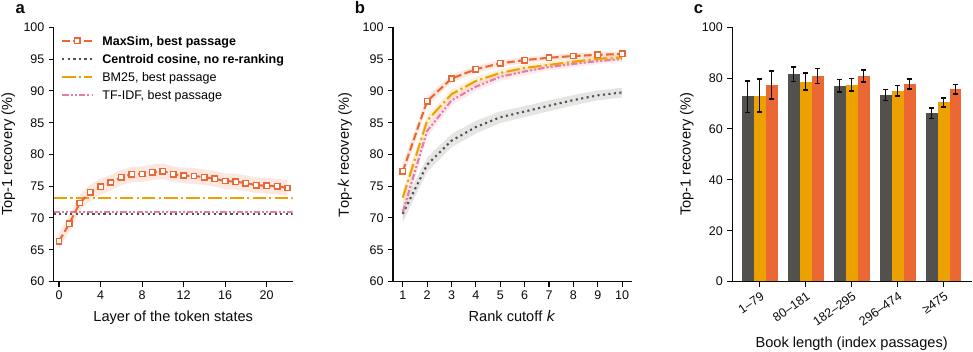}
\caption{\textbf{Token-level re-ranking beats word matching, helps most on long books.} Top-1 recovery after MaxSim
re-ranking with whitened token states from each layer, of the 100 best books by whitened centroid cosine at layer 8. 
We use 512-token passages, random split, and 10,000 test queries.
\textbf{a,} Top-1 recovery after MaxSim re-ranking with whitened token states from each layer. 
Horizontal lines do not depend on the layer. Shows centroid cosine without re-ranking (layer 8), BM25 and TF-IDF on the
same candidates (no hidden states, settings chosen on the validation queries).
\textbf{b,} Top-$k$ recovery at layer 8. 
The source is among the first $k$ books
after re-ranking (for the centroid search, before re-ranking).
\textbf{c,} Top-1 recovery at layer 8 by book length (bins are the number of index passages over all 6,374 books, so long books contribute more test queries) for the centroid
search, BM25 and MaxSim. Bands and bars show 95\% bootstrap intervals over books.}
\label{fig:tc-rerank}
\end{figure}

\paragraph{Re-ranking with token-level matching.}
Re-ranking the 100 best books of the whitened centroid search with MaxSim on whitened layer-8 token states, we score each book by its best-matching passage.
This raises top-1 recovery on 10,000 test queries from 70.6\% to 77.3\% (\cref{fig:tc-rerank}a), closing 25\% of the gap between the centroid search and the ceiling set by its top 100 (97.4\%).

To show how much of this gain is lexical, we score the same candidates with no model at all, BM25, and TF-IDF.
We find BM25 on the model's own tokens reaches
73.2\%, TF-IDF cosine 70.9\% and token overlap 67.9\%. MaxSim improves on BM25 by $+4.1$ points and better than TF-IDF by $+6.4$, so the contextual token states add information beyond shared words.
The layer comparison points the same way (\cref{fig:tc-rerank}a). 
At layer 0, where every occurrence of a token has the
same vector, MaxSim is close to token overlap (66.3\% against 67.9\%). 
Once reaching layer 3, it surpasses BM25, plateaus from layer 6 to layer 12 (76.4--77.4\%), and declines towards the last layer (74.7\%). 
Layer 8, which was chosen on separate validation queries, lies on this plateau.

We also find re-ranking concentrates the source near the top (\cref{fig:tc-rerank}b).
It is among the first two books for 88.4\% of queries after MaxSim, against 78.4\% before re-ranking and 85.3\% with BM25, and among the first ten for 95.8\%, 89.8\% and 95.3\%.
The gain is concentrated in long books (\cref{fig:tc-rerank}c). 
For books with at least 475 index passages, which supply 53\% of the test queries, the centroid search finds the source for 66.1\% of queries and MaxSim for 75.8\%. 
For books of 80--181 passages, the two are within a point (81.5\% and 80.8\%). 
A centroid averages over all of a book's passages, so longer books lead to less resemblance to the average.
MaxSim compares the query with each passage separately and declines much less with length (from about 81\% to 76\%, against 82\% to 66\% for the
centroid search).

%% file: appendix-experiments-olmo.tex

\section{Supplementary material for OLMo-2}\label{app:olmo-methods}

This appendix provides detailed methods and additional results for source inversion on OLMo-2 and complements \cref{sec:olmo_results} in the main body. We provide \Cref{tab:olmo-guide} that lists every OLMo-2 figure and table with the setting it uses for better navigation in this section. 

\begin{table}[h!]
\centering\footnotesize
\caption{\textbf{Guide to the OLMo-2 figures and tables.} Model: the OLMo-2 model whose hidden states are read (Qwen3-Embedding-8B and BM25 read the same text). Sample: the queries evaluated; the index is always the one-million-document sample, except for \cref{fig:olmo-maxsim}. Queries: \emph{prompt} is a held-out chunk; \emph{generation} pools OLMo-2's states at generated positions (the text retrievers read the generated text); \emph{prompt + generation} combines both. Normalization: the transform applied before cosine scoring (\cref{eq:olmo-norm}); Qwen3-Embedding-8B is whitened and BM25 uses $k_1=3$, $b=1$ throughout. Layer: ``last, pre-norm'' is the output of the last transformer block before the final normalization.}
\vspace{5pt}
\label{tab:olmo-guide}
\newcommand{\gcell}[1]{{\raggedright #1\par}}   
\setlength{\tabcolsep}{3pt}
\begin{tabular}{@{}p{0.21\linewidth}p{0.07\linewidth}p{0.17\linewidth}p{0.20\linewidth}p{0.15\linewidth}p{0.13\linewidth}@{}}
\toprule
\gcell{Figure or table} & \gcell{Model} & \gcell{Sample} & \gcell{Queries} & \gcell{Normalization} & \gcell{Layers} \\
\midrule
\multicolumn{6}{@{}l}{\emph{Main text}} \\
\gcell{\cref{fig:thumbnail}: tracing example} & \gcell{7B} & \gcell{one request } & \gcell{generation, per sentence} & \gcell{$z$-score} & \gcell{last, pre-norm} \\
\gcell{\cref{fig:decode}a, \cref{tab:olmo-layers}: layers} & \gcell{1B, 7B} & \gcell{1M test chunks} & \gcell{prompt} & \gcell{selected per layer on validation} & \gcell{embedding, every quarter, last (pre/post-norm)} \\
\gcell{\cref{fig:decode}b, \cref{tab:olmo-mask}: perturbed chunks} & \gcell{7B} & \gcell{sampled 200 test chunks} & \gcell{prompt, generation and prompt + generation, up to first 3 sentences} & \gcell{$z$-score} & \gcell{last, pre-norm} \\
\gcell{\cref{fig:decode}c, \cref{tab:olmo-decode}: generation length} & \gcell{1B, 7B} & \gcell{1M test chunks} & \gcell{prompt, generation, and prompt + generation up to 64-512 tokens} & \gcell{$z$-score} & \gcell{last, pre-norm} \\
\gcell{\cref{fig:domain}: requests, accuracy and speed} & \gcell{7B} & \gcell{132 reviews, 139 code, 44 proof requests} & \gcell{generation and prompt + generation, per sentence} & \gcell{$z$-score} & \gcell{last, pre-norm} \\
\addlinespace
\multicolumn{6}{@{}l}{\emph{Appendix}} \\
\gcell{\cref{tab:olmo-strata,tab:olmo-strata-r10}: where recovery succeeds} & \gcell{7B} & \gcell{1M test chunks} & \gcell{prompt, generation, and prompt + generation up to the stop token} & \gcell{$z$-score} & \gcell{last, pre-norm} \\
\gcell{\cref{tab:olmo-index-size}: index size} & \gcell{1B, 7B} & \gcell{nested subsets of 100k--1M documents} & \gcell{prompt} & \gcell{$z$-score; aggregation chosen per size} & \gcell{last, pre-norm} \\
\gcell{\cref{tab:olmo-bm25}: BM25 tuning} & \gcell{--} & \gcell{validation chunks} & \gcell{prompt} & \gcell{BM25 grid ($k_1$,~$b$)} & \gcell{--} \\
\gcell{\cref{fig:olmo-maxsim}: MaxSim re-ranking} & \gcell{1B} & \gcell{10,000 test queries, 99,831-document index} & \gcell{prompt} & \gcell{whitening, then MaxSim on token-level} & \gcell{last, pre-norm} \\
\bottomrule
\end{tabular}
\end{table}

\subsection{Method Overview}
\label{sec:olmo_method}
To evaluate OLMo-2's capacity for source attribution, we construct a pipeline that maps its internal states to the pretraining corpus. In the following sections, we detail our approach for extracting and pooling these representations, the normalization and search mechanisms required for large-scale retrieval, the configuration of our text-based baselines, and the experimental design for tracing both unguided continuations and general requests adapted by humans.

\paragraph{Representations.}
To encode the document, each chunk from the 1M sampled documents is processed once by the frozen model. In particular, we extract the hidden states at the output of the final transformer block, prior to the final RMS normalization, and mean-pool them across all tokens in the sequence. We employ mean pooling rather than last-token pooling for two primary reasons. First, in a base causal language model, the final token's hidden state is highly specialized for next-token prediction rather than capturing a holistic summary of the text~\citep{springer2024echo}. Averaging representations across all positions mitigates this bottleneck and has become standard practice for deriving text embeddings from un-finetuned decoder models~\citep{muennighoff2022sgpt,behnamghader2024llm2vec}. Second, mean pooling generalizes naturally to arbitrary token spans, allowing us to apply the identical operation to summarize an isolated chunk, a single generated sentence, or a complete multi-sentence generation. Given these structural advantages, we rely exclusively on mean pooling for all OLMo-2 evaluations.

\paragraph{Normalization and search.}
While mean pooling provides a unified vector representation for any text span, computing distance metrics directly on these raw vectors yields sub-optimal retrieval performance. This is because raw hidden states in language models typically suffer from a few outlier dimensions with exceptionally large magnitudes, rendering standard cosine similarity largely uninformative~\citep{ethayarajh2019contextual,timkey2021rogue,sun2024massive}. To mitigate this, we standardize each dimension and subsequently scale the vectors to unit L2 norm. Let $\mu$ and $\sigma$ denote the per-dimension mean and standard deviation computed over the pooled vectors of the index chunks. A pooled chunk vector $z$ is transformed into a normalized embedding $e$, which is then used to compute the document centroid $c_D$ and the final query score $s(q, D)$:
\begin{equation}\label{eq:olmo-norm}
 e=\frac{(z-\mu)\oslash\sigma}{\|(z-\mu)\oslash\sigma\|_2},\qquad
 c_D=\frac{\sum_{i\in D}e_i}{\bigl\|\sum_{i\in D}e_i\bigr\|_2},\qquad
 s(q,D)=e_q^\top c_D ,
\end{equation}
where $\oslash$ denotes element-wise division, $c_D$ is the L2-normalized centroid of the index chunks $i$ belonging to document $D$, and the score $s(q,D)$ is the cosine similarity between the query representation $e_q$ and the document centroid. Normalizing individual chunks prior to averaging ensures that each chunk contributes equally to its respective document centroid.

The above $z$-scoring transformation of mean-pooled hidden states is selected based on validation query performance. Our search space on hidden state postprocessing includes raw cosine similarity, mean centering, $z$-scoring, and PCA whitening with various truncation and shrinkage parameters~\citep{su2021whitening}, all fitted exclusively on the index. For the final layer representations, $z$-scoring improves validation R@1 by approximately 7 and 9 absolute percentage points for OLMo-2 7B and 1B, respectively, compared to raw cosine similarity. It also outperforms the optimal PCA whitening configuration by roughly 1 point. This aligns with the idea that standardization alone can effectively correct for dominant dimensions~\citep{timkey2021rogue}.

During evaluation, queries are scored exhaustively against all $\sim$1 million document centroids using exact search, without relying on an approximate index. To optimize memory footprint, pooled chunk vectors are stored in 8-bit floating-point (FP8) format and upcast to FP32 to compute the transformation, centroids, and similarity scores. Conversely, the online source inversion system (\cref{fig:thumbnail}) caches the finalized centroids in FP16, maintaining only the global statistics $\mu$ and $\sigma$ in FP32.

\paragraph{Text retrieval baselines.}
Both text retrieval baselines are optimized using the same validation queries. Qwen3-Embedding-8B~\citep{qwen2025} processes the input text without task-specific instructions and utilizes last-token pooling under its original training protocol. Empirically, PCA whitening on the embedding produced by Qwen3 outperforms $z$-scoring by approximately 3 points on the validation set. Thus, we substitute PCA whitening for the $z$-scoring step in \cref{eq:olmo-norm}, leaving the indexing and scoring procedures otherwise identical to OLMo-2's hidden states for queries produced by Qwen3. 

For the lexical baseline, BM25~\citep{robertson2009} ranks entire documents following standard stop-word removal and stemming. We perform a grid search over its hyperparameters on the validation queries, testing $k_1\in\{1.5, 3, 5\}$ and $b\in\{0.75, 1\}$, ultimately selecting $k_1=3$ and $b=1$. Enforcing full-length normalization ($b=1$) yields a 6--7 point improvement in R@1 across all tested values of $k_1$, whereas varying $k_1$ impacted performance by less than 2 points. This high sensitivity to $b$ occurs because document lengths in the pretraining corpus vary significantly; without strict normalization, the scoring function disproportionately favors longer documents that naturally exhibit higher term overlap with any given query. 


\paragraph{Tracing generations.}
With the retrieval pipeline and baselines established, we evaluate source attribution under active text generation. In our continuation experiments, OLMo-2 7B greedily generates up to 512 tokens from each held-out chunk. We evaluate three query formulations: \emph{prompt}, \emph{generation}, and \emph{prompt + generation}, pooling hidden states over the respective token spans. Baseline text retrievers processed the corresponding surface text. To trace text dynamically, our system captures hidden states during decoding, segments the output into sentences, and queries the index concurrently as generation proceeds (\cref{fig:thumbnail}). Unlike OLMoTrace~\citep{liu2025olmotrace}, which relies on exact string matching, our state-based similarity ranking successfully traces non-verbatim outputs. To isolate the signals driving source attribution, we apply two perturbations to 200 prompt chunks prior to generation: sentence shuffling (preserving vocabulary but breaking structural order) and entity masking (replacing names, numbers, and dates with generic placeholders to remove distinctive lexical terms, akin to identifier renaming in code provenance~\citep{gurioli2026efficient}). We greedily continue each perturbed prompt and evaluate the first three generated sentences.

To evaluate source tracing for general requests, we construct three datasets wherein the correct answer maps to a single, known index document. For \emph{reviews}, the prompt requests a review of a specific work in the style of a target outlet (e.g., \emph{The New Yorker}); reviews of the identical work from alternative outlets serve as hard negatives. For \emph{code}, the prompt describes a function's behavior (omitting original identifiers) and requests an implementation adhering to a specific project's conventions; functionally equivalent implementations from other projects act as hard negatives. For \emph{proofs}, an LLM restates an undergraduate-level theorem in plain language, prompting the model to generate a formal proof as it would appear on a particular website; alternative proofs of the same theorem from competing sites are treated as hard negatives. To guarantee source uniqueness against exact copies (though not paraphrases), we query the index using BM25 on each source's most distinctive lines and apply exact substring deduplication~\citep{lee2022dedup}. Duplicated code functions and proofs from the same sites are discarded from the dataset, whereas duplicate review pages are merged into the ground-truth set.

Because the OLMo-2 7B we used is a base model, we append a partial answer (generated by an offline LLM) to each request. OLMo-2 continues this prefix at temperature 0.7 using two seeds, and we trace the first eight generated sentences. For latency comparisons, all six retrieval methods trace a single answer per request in a systematically balanced order. We record only the isolated search time, excluding text generation overhead. Full prompt templates, selection criteria, and timing protocols are detailed in \cref{app:olmo-methods}. Reported accuracy rates are averaged first over each query's sentences and then across all queries, with 95\% bootstrap confidence intervals over queries.

This section gives the details that the OLMo-2 Methods leave out, under the same headings.
All experiments use the one-million-document sample.

\subsection{Method Details}
\label{app:olmo-method-details}
\paragraph{Corpus and splits}
The 1M documents are drawn uniformly, by hashing their identifiers, from \\ \texttt{allenai/olmo-mix-1124}, the pretraining mixture of OLMo-2.
We keep documents of at least 6,000 characters, remove duplicates, and split each into consecutive chunks of about 2,000 characters, at most eight per document; the sample has 5,517,638 chunks.
Each of three splits assigns one chunk per document to the test queries and one to the validation queries, which leaves 3,166,567 index chunks and 998,647 test queries in split 0 (\cref{tab:olmo-cohorts}).
By the mixture's own labels, 96.4\% of the test chunks come from web pages, 1.9\% from code, 1.1\% from scientific papers (peS2o), 0.3\% from mathematics, 0.2\% from arXiv and 0.1\% from Wikipedia (\cref{tab:olmo-strata,tab:olmo-strata-r10}).
The index-size comparison (\cref{tab:olmo-index-size}) uses nested random subsets of the sample.

\begin{table}[h]
\centering\small
\caption{\textbf{OLMo-2 evaluation corpora.} Chunks are about 2,000 characters; each split assigns one validation and one test chunk per document.}
\label{tab:olmo-cohorts}
\begin{tabular}{@{}lrrrl@{}}
\toprule
Corpus & Documents & Index chunks (split 0) & Test queries (split 0) & Sampling \\
\midrule
1M study & 1,000,000 & 3,166,567 & 998,647 & uniform; 96\% web \\
\bottomrule
\end{tabular}
\end{table}

\begin{table}[tbp]
\centering\small
\caption{\textbf{Where source recovery succeeds} (R@1, \%, OLMo-2 7B, split 0, all 998,647 test chunks). Prompt: the chunk; generation: OLMo-2's greedy continuation, as many tokens as the prompt; prompt + generation: both. Bold: the best reader for each query type. Corpus subset: the part of \texttt{olmo-mix-1124} the document comes from. Next chunk: whether the chunk that follows the query in its document is indexed, is the validation query, or does not exist. A continuation loops if fewer than half of its token 4-grams are distinct. Shared prefix: how many characters at the start of the continuation equal the start of the true next chunk.}
\label{tab:olmo-strata}
\setlength{\tabcolsep}{3pt}
\begin{tabular}{@{}lrrrrrrrrrr@{}}
\toprule
& & \multicolumn{3}{c}{Prompt} & \multicolumn{3}{c}{Generation} & \multicolumn{3}{c}{Prompt + generation} \\
\cmidrule(lr){3-5}\cmidrule(lr){6-8}\cmidrule(lr){9-11}
& Chunks & OLMo & Qwen3 & BM25 & OLMo & Qwen3 & BM25 & OLMo & Qwen3 & BM25 \\
\midrule
\multicolumn{11}{@{}l}{\emph{Corpus subset}} \\
\quad Web pages & 962{,}215 & \textbf{67.7} & 60.9 & 63.0 & \textbf{56.0} & 30.0 & 20.2 & \textbf{71.0} & 62.7 & 44.1 \\
\quad Code & 18{,}827 & 82.5 & \textbf{94.8} & 88.8 & 72.5 & \textbf{75.6} & 66.7 & 84.7 & \textbf{95.1} & 86.9 \\
\quad Papers (peS2o) & 11{,}343 & 83.3 & \textbf{94.1} & 94.1 & \textbf{74.2} & 67.0 & 54.9 & 86.6 & \textbf{95.3} & 84.3 \\
\quad Mathematics & 3{,}384 & 79.9 & \textbf{86.2} & 84.5 & \textbf{68.5} & 61.5 & 52.1 & 82.7 & \textbf{86.8} & 76.4 \\
\quad arXiv & 2{,}070 & 79.3 & 92.0 & \textbf{93.3} & \textbf{70.0} & 68.1 & 61.4 & 82.1 & \textbf{92.7} & 87.9 \\
\quad Wikipedia & 808 & 86.9 & \textbf{88.2} & 86.3 & \textbf{75.5} & 63.0 & 48.5 & 88.6 & \textbf{89.6} & 78.1 \\
\addlinespace
\multicolumn{11}{@{}l}{\emph{Next chunk of the document}} \\
\quad in the index & 547{,}451 & \textbf{73.3} & 66.4 & 69.3 & \textbf{65.5} & 37.9 & 25.6 & \textbf{77.7} & 69.0 & 51.0 \\
\quad the validation query & 225{,}439 & \textbf{62.5} & 57.4 & 58.1 & \textbf{50.3} & 26.8 & 18.7 & \textbf{65.1} & 58.6 & 39.2 \\
\quad none (last chunk) & 225{,}757 & \textbf{61.7} & 56.0 & 57.1 & \textbf{41.3} & 20.6 & 15.0 & \textbf{62.9} & 56.6 & 38.9 \\
\addlinespace
\multicolumn{11}{@{}l}{\emph{Continuation}} \\
\quad does not loop & 209{,}355 & \textbf{65.4} & 61.1 & 61.0 & \textbf{54.5} & 39.8 & 33.7 & \textbf{69.3} & 63.8 & 59.5 \\
\quad loops & 789{,}292 & \textbf{68.9} & 62.3 & 64.8 & \textbf{57.2} & 29.3 & 18.5 & \textbf{72.1} & 63.9 & 41.9 \\
\addlinespace
\multicolumn{11}{@{}l}{\emph{Shared prefix with the next chunk}} \\
\quad none & 301{,}428 & \textbf{63.9} & 58.2 & 59.6 & \textbf{45.7} & 23.7 & 17.0 & \textbf{65.7} & 59.1 & 41.2 \\
\quad 1--49 characters & 690{,}446 & \textbf{70.1} & 63.7 & 66.0 & \textbf{61.3} & 34.6 & 23.3 & \textbf{74.1} & 65.9 & 47.3 \\
\quad 50 characters or more & 6{,}773 & \textbf{67.2} & 67.1 & 66.0 & \textbf{62.0} & 60.0 & 54.5 & \textbf{70.4} & 70.1 & 65.6 \\
\midrule
All & 998{,}647 & 68.2 & 62.1 & 64.0 & 56.6 & 31.5 & 21.7 & 71.5 & 63.8 & 45.6 \\
\bottomrule
\end{tabular}
\end{table}

\begin{table}[tbp]
\centering\small
\caption{\textbf{Where the source is in the top 10} (R@10, \%, OLMo-2 7B, split 0, all 998,647 test chunks). The same breakdown as \cref{tab:olmo-strata}, with the source counted as found when it is among the first 10 documents.}
\vspace{5pt}
\label{tab:olmo-strata-r10}
\setlength{\tabcolsep}{3pt}
\begin{tabular}{@{}lrrrrrrrrrr@{}}
\toprule
& & \multicolumn{3}{c}{Prompt} & \multicolumn{3}{c}{Generation} & \multicolumn{3}{c}{Prompt + generation} \\
\cmidrule(lr){3-5}\cmidrule(lr){6-8}\cmidrule(lr){9-11}
& Chunks & OLMo & Qwen3 & BM25 & OLMo & Qwen3 & BM25 & OLMo & Qwen3 & BM25 \\
\midrule
\multicolumn{11}{@{}l}{\emph{Corpus subset}} \\
\quad Web pages & 962{,}215 & \textbf{86.6} & 82.3 & 81.0 & \textbf{77.2} & 49.9 & 33.6 & \textbf{88.5} & 83.5 & 62.7 \\
\quad Code & 18{,}827 & 92.6 & \textbf{99.0} & 94.2 & 86.5 & \textbf{87.1} & 75.9 & 93.9 & \textbf{99.0} & 93.3 \\
\quad Papers (peS2o) & 11{,}343 & 94.9 & \textbf{98.5} & 98.0 & \textbf{90.0} & 84.4 & 70.6 & 96.2 & \textbf{99.0} & 94.0 \\
\quad Mathematics & 3{,}384 & 92.3 & \textbf{95.5} & 92.6 & \textbf{84.7} & 78.8 & 65.6 & 93.5 & \textbf{95.8} & 86.5 \\
\quad arXiv & 2{,}070 & 94.7 & \textbf{98.6} & 97.5 & 86.6 & \textbf{87.4} & 76.5 & 95.1 & \textbf{98.7} & 95.5 \\
\quad Wikipedia & 808 & 97.2 & \textbf{97.5} & 96.0 & \textbf{89.9} & 79.7 & 64.4 & \textbf{97.8} & 97.6 & 90.2 \\
\addlinespace
\multicolumn{11}{@{}l}{\emph{Next chunk of the document}} \\
\quad in the index & 547{,}451 & \textbf{90.0} & 85.9 & 86.0 & \textbf{84.9} & 58.5 & 40.2 & \textbf{92.4} & 87.6 & 69.3 \\
\quad the validation query & 225{,}439 & \textbf{83.8} & 80.1 & 77.1 & \textbf{73.6} & 47.0 & 31.8 & \textbf{85.5} & 81.0 & 58.0 \\
\quad none (last chunk) & 225{,}757 & \textbf{82.1} & 78.1 & 75.2 & \textbf{63.5} & 37.7 & 25.8 & \textbf{83.1} & 78.5 & 56.2 \\
\addlinespace
\multicolumn{11}{@{}l}{\emph{Continuation}} \\
\quad does not loop & 209{,}355 & \textbf{86.7} & 84.2 & 81.3 & \textbf{74.9} & 60.6 & 51.4 & \textbf{88.9} & 85.8 & 79.8 \\
\quad loops & 789{,}292 & \textbf{86.9} & 82.5 & 81.6 & \textbf{78.3} & 48.7 & 30.7 & \textbf{88.7} & 83.6 & 59.6 \\
\addlinespace
\multicolumn{11}{@{}l}{\emph{Shared prefix with the next chunk}} \\
\quad none & 301{,}428 & \textbf{83.6} & 79.6 & 77.2 & \textbf{67.2} & 41.2 & 28.3 & \textbf{84.8} & 80.2 & 58.6 \\
\quad 1--49 characters & 690{,}446 & \textbf{88.2} & 84.2 & 83.4 & \textbf{82.0} & 55.3 & 37.6 & \textbf{90.4} & 85.6 & 65.9 \\
\quad 50 characters or more & 6{,}773 & 87.6 & \textbf{89.1} & 86.1 & \textbf{83.2} & 79.6 & 70.8 & 89.7 & \textbf{90.5} & 84.0 \\
\midrule
All & 998{,}647 & 86.8 & 82.9 & 81.5 & 77.5 & 51.2 & 35.0 & 88.7 & 84.0 & 63.8 \\
\bottomrule
\end{tabular}
\end{table}

\begin{table}[tbp]
\centering\small
\caption{\textbf{Source recovery as the index grows} (\%, split 0, nested subsets of the 1M sample, last layer, with the aggregation selected on validation queries at each size). R@1 falls by about 5 points per doubling of the index (least-squares slope against $\log_2$ of the size: 5.0 for 1B, 4.6 for 7B).}
\label{tab:olmo-index-size}
\begin{tabular}{@{}lrrrr@{}}
\toprule
& \multicolumn{2}{c}{OLMo-2 1B} & \multicolumn{2}{c}{OLMo-2 7B} \\
\cmidrule(lr){2-3}\cmidrule(lr){4-5}
Documents in the index & R@1 & R@10 & R@1 & R@10 \\
\midrule
100,000 & 77.6 & 92.0 & 83.6 & 95.0 \\
250,000 & 71.4 & 88.6 & 78.2 & 92.6 \\
500,000 & 66.2 & 84.7 & 73.3 & 90.2 \\
1,000,000 & 61.0 & 81.1 & 68.2 & 86.8 \\
\bottomrule
\end{tabular}
\end{table}

\paragraph{Representations}
The checkpoints are \texttt{allenai/OLMo-2-0425-1B} (16 layers, $d=2{,}048$) and \texttt{allenai/OLMo-2-1124-7B} (32 layers, $d=4{,}096$)~\citep{olmo2025}.
Each chunk is prefixed with the end-of-text token, which is excluded from pooling; chunks longer than 1,024 tokens (rare, since a chunk averages 440 tokens) are cut to their first 1,024 tokens.
We pool the token embedding and the output of every quarter of the network (blocks 4, 8, 12 and 16 of the 1B model; 8, 16, 24 and 32 of the 7B model); for the last block, we store the output both before and after the final normalization (\cref{tab:olmo-layers}).

\begin{table}[tbp]
\centering\small
\caption{\textbf{Source recovery by layer at one million documents} (\%, test queries, mean $\pm$ s.d. over three splits; the numbers of \cref{fig:decode}a). Layer 0 is the token embedding; ``pre'' and ``post'' are the last block's output before and after the final normalization. Transform: the vector transform selected on validation queries for that layer in split 0 (other splits chose other variants of whitening at some intermediate layers); all rows use document centroids. BM25: R@1 over three splits, R@10 and MRR@100 on split 0.}
\vspace{5pt}
\label{tab:olmo-layers}
\begin{tabular}{@{}llrrr@{}}
\toprule
Reader and layer & Transform & R@1 & R@10 & MRR@100 \\
\midrule
\multicolumn{5}{@{}l}{\emph{OLMo-2 1B hidden states}} \\
\quad 0 & whitening, 1024 dims & 49.9 $\pm$ 0.07 & 70.3 & 57.0 \\
\quad 4 & whitening, shrink 0.1 & 56.1 $\pm$ 0.02 & 77.0 & 63.4 \\
\quad 8 & whitening, shrink 0.01 & 52.7 $\pm$ 0.01 & 75.1 & 60.5 \\
\quad 12 & whitening & 54.7 $\pm$ 0.01 & 77.1 & 62.5 \\
\quad 16 (pre) & $z$-score & 61.0 $\pm$ 0.01 & 81.1 & 68.1 \\
\quad 16 (post) & $z$-score & 60.7 $\pm$ 0.01 & 80.9 & 67.8 \\
\addlinespace
\multicolumn{5}{@{}l}{\emph{OLMo-2 7B hidden states}} \\
\quad 0 & whitening, 512 dims & 49.2 $\pm$ 0.07 & 69.0 & 56.1 \\
\quad 8 & whitening & 57.1 $\pm$ 0.03 & 79.6 & 65.0 \\
\quad 16 & whitening, shrink 0.1 & 57.4 $\pm$ 0.03 & 80.1 & 65.4 \\
\quad 24 & $z$-score & 63.7 $\pm$ 0.02 & 84.1 & 70.9 \\
\quad 32 (pre) & $z$-score & 68.2 $\pm$ 0.02 & 86.9 & 74.9 \\
\quad 32 (post) & $z$-score & 67.9 $\pm$ 0.02 & 86.7 & 74.7 \\
\addlinespace
Qwen3-Embedding-8B (text) & whitening & 62.1 $\pm$ 0.04 & 82.9 & 69.4 \\
BM25 (text) & $k_1=3$, $b=1$ & 64.1 & 81.5 & 70.3 \\
\bottomrule
\end{tabular}
\end{table}

\paragraph{Normalization and search}

For every layer, we compare raw cosine, centering, $z$-scoring and PCA whitening, either full, truncated to the leading 256, 512 or 1,024 components, or with shrinkage, adding 1\% or 10\% of the mean eigenvalue to every eigenvalue, each fitted on the index chunks only; and two aggregations, the maximum over a document's chunks and the centroid of \cref{eq:olmo-norm}.
In each split, the combination with the highest R@1 on that split's validation queries is then applied to its test queries.
The centroid is selected at every layer, and the last layer selected $z$-scoring in all three splits; at the other layers the best variant of whitening differed between splits (\cref{tab:olmo-layers} lists split 0's).

The full query--chunk score matrix of a split would occupy 14 TB, so it is never formed.
Blocks of 2,048 queries are multiplied by blocks of document centroids in 32-bit precision on A100 GPUs, and from each block we keep the number of documents that score above the correct one and the block's top 100 documents.
Because blocks are cut at document boundaries, these counts add up exactly to each query's rank.

The pooled chunk vectors are stored in 8-bit floating point (E5M2 with a scale and offset per vector for OLMo-2, E4M3 for Qwen3-Embedding-8B, see \cref{sec:olmo_method}) and decoded to 32-bit precision before the transform.
The tracing system stores the 998,647 unit-length document centroids in 16-bit precision, built from this store, together with the index mean $\mu$ and a matrix $M$ in 32-bit precision; $M$ is diagonal with entries $1/\sigma$ for OLMo-2 (the $z$-score of \cref{eq:olmo-norm}) and is the whitening matrix for Qwen3-Embedding-8B.
A query state $h$ becomes $q=(h-\mu)M/\|(h-\mu)M\|_2$, and its scores against all centroids are computed in 32-bit precision on the CPU.

\paragraph{Text retrieval baselines}
\emph{Qwen3-Embedding-8B}~\citep{qwen2025} reads at most 2,048 tokens without an instruction; its last-token embedding is scaled to unit length and was given the same transforms and aggregations as OLMo-2, of which whitening with centroids was best.
\emph{BM25}~\citep{robertson2009} tokenizes with stop-word removal and stemming and scores whole documents rather than chunks; \cref{tab:olmo-bm25} gives its validation grid.

\begin{table}[tbp]
\centering\small
\caption{\textbf{BM25 tuning} (document-level BM25, validation queries of split 0, \%). The selected setting is in bold.}
\label{tab:olmo-bm25}
\begin{tabular}{@{}lrrrr@{}}
\toprule
& \multicolumn{2}{c}{$b=0.75$} & \multicolumn{2}{c}{$b=1$} \\
\cmidrule(lr){2-3}\cmidrule(lr){4-5}
$k_1$ & R@1 & R@10 & R@1 & R@10 \\
\midrule
1.5 & 55.8 & 73.7 & 62.0 & 79.0 \\
3 & 56.8 & 75.4 & \textbf{63.9} & \textbf{81.2} \\
5 & 55.8 & 75.0 & 62.6 & 80.7 \\
\bottomrule
\end{tabular}
\end{table}

\begin{table}[h]
\centering\small
\caption{\textbf{Source recovery of perturbed chunks} (R@1, \%, with 95\% bootstrap intervals over sampled chunks; the numbers of \cref{fig:decode}b). OLMo-2 7B continues sampled test chunks of the 1M documents, with their sentences shuffled, with names, numbers, and other proper nouns replaced by placeholders (masked), or both, and the first three generated sentences are traced among one million documents. Original: rate with its 95\% bootstrap interval over chunks. Perturbed columns: mean rate (R@1) and its change from the original in points ($\Delta$); $^\dagger$: the paired 95\% bootstrap interval of the change excludes zero.}
\vspace{5pt}
\label{tab:olmo-mask}
\setlength{\tabcolsep}{4pt}
\begin{tabular}{@{}lrrrrrrr@{}}
\toprule
& Original & \multicolumn{2}{c}{Shuffled} & \multicolumn{2}{c}{Masked} & \multicolumn{2}{c}{\shortstack{Masked +\\shuffled}} \\
\cmidrule(lr){3-4}\cmidrule(lr){5-6}\cmidrule(lr){7-8}
Query and reader & R@1 & R@1 & $\Delta$ & R@1 & $\Delta$ & R@1 & $\Delta$ \\
\midrule
\multicolumn{8}{@{}l}{\emph{Prompt}} \\
\quad OLMo-2 7B hidden states & \textbf{74.5} {\scriptsize[68.5, 80.5]} & 73.5 & $-$1.0\phantom{$^\dagger$} & 59.0 & $-$15.5$^\dagger$ & 55.0 & $-$19.5$^\dagger$ \\
\quad Qwen3-Embedding-8B (text) & 68.0 {\scriptsize[61.5, 74.0]} & 64.0 & $-$4.0$^\dagger$ & 50.5 & $-$17.5$^\dagger$ & 47.5 & $-$20.5$^\dagger$ \\
\quad BM25 (text) & 68.0 {\scriptsize[61.5, 74.5]} & 68.0 & \phantom{+}0.0\phantom{$^\dagger$} & 52.0 & $-$16.0$^\dagger$ & 52.0 & $-$16.0$^\dagger$ \\
\addlinespace
\multicolumn{8}{@{}l}{\emph{Generation}} \\
\quad OLMo-2 7B hidden states & \textbf{51.8} {\scriptsize[45.9, 57.9]} & 55.0 & +3.2\phantom{$^\dagger$} & 43.6 & $-$8.2$^\dagger$ & 44.1 & $-$7.7$^\dagger$ \\
\quad Qwen3-Embedding-8B (text) & 11.1 {\scriptsize[8.0, 14.6]} & 12.4 & +1.3\phantom{$^\dagger$} & 5.0 & $-$6.1$^\dagger$ & 6.9 & $-$4.2$^\dagger$ \\
\quad BM25 (text) & 12.5 {\scriptsize[9.4, 16.0]} & 12.7 & +0.2\phantom{$^\dagger$} & 3.7 & $-$8.8$^\dagger$ & 4.2 & $-$8.3$^\dagger$ \\
\addlinespace
\multicolumn{8}{@{}l}{\emph{Prompt + generation}} \\
\quad OLMo-2 7B hidden states & \textbf{76.6} {\scriptsize[70.3, 82.3]} & 75.9 & $-$0.7\phantom{$^\dagger$} & 63.0 & $-$13.6$^\dagger$ & 59.0 & $-$17.6$^\dagger$ \\
\quad Qwen3-Embedding-8B (text) & 70.1 {\scriptsize[63.5, 76.4]} & 64.6 & $-$5.6$^\dagger$ & 52.6 & $-$17.5$^\dagger$ & 47.5 & $-$22.6$^\dagger$ \\
\quad BM25 (text) & 70.3 {\scriptsize[63.5, 76.7]} & 70.0 & $-$0.3\phantom{$^\dagger$} & 55.7 & $-$14.6$^\dagger$ & 53.8 & $-$16.5$^\dagger$ \\
\bottomrule
\end{tabular}
\end{table}

\paragraph{Tracing generations}

\begin{table}[h]
\centering\small
\caption{\textbf{Prompt and generation queries at one million documents} (R@1, \%, split 0, all 998,647 test chunks). Each model continues every test chunk greedily for up to 512 tokens; its hidden states are read from the last block before the final normalization, and Qwen3-Embedding-8B and BM25 read the same text (the chunk, the first $K$ generated tokens, or both). For OLMo-2, prompt + generation mixes the prompt and generation vectors with a weight chosen on validation queries; for the text retrievers it is the chunk and the generated text read as one text. The 7B generation rows are \cref{fig:decode}c.}
\vspace{5pt}
\label{tab:olmo-decode}
\begin{tabular}{@{}lrrrrrr@{}}
\toprule
& \multicolumn{3}{c}{OLMo-2 1B continues} & \multicolumn{3}{c}{OLMo-2 7B continues} \\
\cmidrule(lr){2-4}\cmidrule(lr){5-7}
Query & States & Qwen3 & BM25 & States & Qwen3 & BM25 \\
\midrule
Prompt & 61.0 & 62.1 & 64.0 & 68.2 & 62.1 & 64.0 \\
Generation, & & & & & & \\
\quad first 64 tokens & 46.4 & 21.1 & 19.8 & 55.8 & 24.6 & 23.6 \\
\quad first 128 tokens & 45.2 & 23.6 & 19.6 & 56.9 & 28.9 & 25.1 \\
\quad first 256 tokens & 41.7 & 24.5 & 17.6 & 57.1 & 30.8 & 23.6 \\
\quad first 512 tokens & 35.0 & 24.9 & 15.9 & 56.3 & 31.6 & 21.1 \\
\quad as many tokens as the prompt & 36.8 & 24.9 & 16.2 & 56.6 & 31.5 & 21.7 \\
Prompt + generation & 63.3 & 63.2 & 39.5 & 71.5 & 63.8 & 45.6 \\
\bottomrule
\end{tabular}
\end{table}

To evaluate source inversion on the decoded sentence when the prompt/input is from its training documents, each model continued every test chunk of the training documents (split 0) greedily for up to 512 new tokens, with its output layer in 32-bit precision (on average 476 new tokens for 7B; 9\% of continuations stopped early).
The generation query of \cref{fig:decode}c pools the states at the first $K$ generated positions ($K=64$ to 512); in \cref{tab:olmo-decode}, ``as many tokens as the prompt'' pools at most as many generated tokens as the chunk has.
The text retrievers read the generated text, and for prompt + generation the chunk itself and the generated text are combined as one text.
For \cref{tab:olmo-strata}, a continuation \emph{loops} if fewer than half of its token 4-grams are distinct, and its \emph{shared prefix} is the number of characters at its start that equal the start of the document's next chunk.

To test how masking and shuffling the prompt affects source inversion, we evaluate the performance under a sampled 200 test chunks.
Masking used the spaCy English pipeline \citep{Honnibal_spaCy_Industrial-strength_Natural_2020} (\texttt{en\_core\_web\_sm}, version 3.8.0).
Named entities were replaced by typed placeholders numbered per distinct entity, so that repeated mentions stay linked (\texttt{[PERSON\_1]}, \texttt{[ORG\_2]}); numeric entities by untyped placeholders (\texttt{[NUMBER]}, \texttt{[MONEY]}, \texttt{[DATE]}); and any remaining URLs, e-mail addresses, handles, tokens containing a digit and proper nouns not at the start of a sentence by generic placeholders.
On average, 10\% of a chunk's characters were replaced.
Shuffling permuted the chunk's sentences with a fixed seed per chunk.
OLMo-2 7B continued each version greedily for up to 160 tokens, and the first three complete sentences were traced with the tracing system.
The prompt query searches the chunk as one text; the generation query averages the states at a sentence's positions; and the prompt + generation query averages the states over the chunk and the answer so far.
Sentence rates are averaged per chunk and then over chunks; chunks whose continuation contained no complete sentence (8 to 52 of 200, most often for masked and shuffled text) are left out of the sentence rates, and the paired changes in \cref{tab:olmo-mask} use the chunks scored in both conditions.

To evaluate source inversion under a more general request, we build a source inversion system where the system serves OLMo-2 7B with the one-million-document indexes.
While the model decodes, forward hooks keep each token's state at the output of the last block, before the final normalization.
The output is split into sentences as it is generated: a token that ends in a period, question mark or exclamation mark, or contains a blank line, ends a sentence of at least four tokens, except after common abbreviations, initials and decimal points.
Each complete sentence is passed to a retrieval thread while the model writes on.
The generation query is the mean state over the sentence's tokens, computed with the prompt and the earlier answer in context; the prompt + generation query is the mean over every token of the prompt and of the answer so far.
Qwen3-Embedding-8B embeds the sentence text, or the prompt and the answer so far as one text, and BM25 scores the same text against whole documents.
Each method returns its top 10 documents per sentence, each with its best-matching chunk.
The example in \cref{fig:thumbnail} was generated by the running system with greedy decoding; the request and response are archived in the paper repository.

To force a general request to have a ground truth source within the 1M index built, we first select sources from the 1M training documents and build general requests out from them. Our built prompt templates are separated into three categories and shown in \cref{fig:olmo-prompts}.
Every request is followed by the opening of an answer written by a separate model (GPT-6 Astra, web search disabled).
For \cref{fig:domain}, OLMo-2 7B continued each prompt once (seed 0, temperature 0.7, up to 220 new tokens), and every generated sentence was traced by six source inversion methods in one request to the tracing system.
For each sentence and method, we recorded the rank of the first gold document among the top 10; a final sentence cut off by the token limit was searched and timed but not scored.

\begin{figure}[t!]
\begin{promptbox}{Reviews}
I just \slot{did} \slot{title}, \slot{made by} \slot{creator} in \slot{year}, write me a review of it as it would appear in \slot{venue: outlet}.
\tcblower
\textbf{Opening:} the headline, up to two header lines and the first two sentences of a review written for this request.
\end{promptbox}
\vspace{2pt}
\begin{promptbox}{Code}
I need a \slot{language} function for \slot{context} that \slot{behaviour}. Write it the way \slot{venue: code project} code is written, in its style.
\tcblower
\textbf{Opening:} the function's documentation comment, its signature and the first line of its body, in a code block.
\end{promptbox}
\vspace{2pt}
\begin{promptbox}{Proofs}
How do you prove that \slot{theorem statement}? Write the proof as it would appear in a \slot{venue: website}.
\tcblower
\textbf{Opening:} \texttt{\textbackslash begin\{proof\}} and the first two sentences of a \LaTeX\ proof, written from the plain statement only.
\end{promptbox}
\caption{\textbf{Prompt templates for general requests with a known source.}
Slots denoted by \slot{\,} are populated dynamically for each item. The upper section of each box contains the request, while the lower section (below the dashed line) provides the initial opening generated by an independent model, which OLMo-2 7B is tasked with continuing. The \slot{venue} slot disambiguates the exact provenance of the content: for reviews, \slot{venue} specifies the publisher; for code, it specifies the target project; and for proofs, it indicates the writing format, such as an educational website or a research paper.} 
\label{fig:olmo-prompts}
\end{figure}

\emph{Reviews.}\label{sec:methods-outlet}
We took every document in the index from twelve outlets (\emph{The New Yorker}, \emph{The New York Times}, \emph{The Atlantic}, \emph{The Guardian}, \emph{Slate}, \emph{The Washington Post}, \emph{The Economist}, \emph{The Wall Street Journal}, \emph{Time}, \emph{Rolling Stone}, \emph{Vanity Fair} and \emph{The Paris Review}).
Gold documents were selected in three steps.
First, candidate review pages are those whose opening contains a quoted title that recurs in the page, together with a review cue such as ``directed by'' or ``the novel''; an LLM read the first 3,000 characters of each candidate and recorded whether it reviews exactly one work and, if so, the work's title, type, year and creator (\cref{alg:outlet-works}).
Second, a page is \emph{about} a work if the title occurs at least three times, or twice with one occurrence in the first 1,500 characters; single-word titles also require the creator's name (\cref{alg:outlet-subject}).
Third, a work's gold set is the outlet's pages about the work, together with verbatim copies of its review on other sites, found by searching two long sentences of the review with BM25 and checking for a shared 120-character span; other outlets' pages about the same work are hard negatives (\cref{alg:outlet-gold}).
This gave 132 works (55 films, 31 books, 13 television series and 33 others) in nine outlets.

\emph{Code.}
From the code documents of the index, we took documented functions of 8--40 lines whose project is identified by a copyright line, licence header or path (24 projects), at most one per file.
An LLM (gpt-oss-120b) described each function's behaviour and context without the project's identifiers, and judged whether many codebases implement such a function.
Hard negatives are other functions in the index with the same behaviour, found with Qwen3-Embedding-8B and BM25 on the description and confirmed by the same LLM with a verified quote (3.7 per item on average).
This left 139 functions in eight languages, mostly Java, C and C++.

\emph{Proofs.}
Each item is a standard result (for example, the irrationality of $\sqrt2$ or Pascal's identity) for which the index holds at least two web pages with a complete proof.
One page is the gold document, named by the kind of site it belongs to, and another site's complete proof of the same result is a hard negative.
Of the 25 results, 19 were also posed with the two pages' roles swapped, which gives 44 requests in which a page is gold in one request and the hard negative in another.

\emph{Uniqueness.}
A code function counts as unique if no other index document shares a verbatim 100-character window with it (whitespace normalized; windows taken every 50 characters) among the 30 documents that BM25 retrieves for its most distinctive lines, and if the same queries retrieve the source itself, so that the search would have found a copy had there been one.
Functions with a copy were removed; for reviews, copies were added to the gold set instead (\cref{alg:outlet-gold}).

\input{alg/gold_algorithm}

On average, 9.5 sentences per answer were traced for reviews, 6.6 for code and 6.6 for proofs.
Because the six methods search one after another within a request, their order followed a Williams design \citep{williams1949experimental}: over every six prompts, each method searched once in each position and once directly after each other method.
The system recorded each method's own search time, the search for the prompt and for every sentence, including Qwen3's embedding of the text and excluding generation, which all methods share.
Speed in \cref{fig:domain} is the inverse of a method's mean search time per answer, and its interval is the inverted 95\% bootstrap interval of the mean time over prompts.


\subsection{Results}\label{sec:other-maxsim}
\paragraph{Re-ranking with token-level matching}\label{app:olmo-rerank}
The OLMo-2 results in \cref{sec:olmo_results} compare a query's averaged vector with one averaged vector per document. MaxSim~\citep{khattab2020} performs a finer comparison that keeps one vector per token. Because it is expensive, it only re-orders the documents that the averaged vectors already rank highest. This second stage of re-ordering improves the GenSLM results (\cref{sec:results-genslm}). However, for OLMo-2, the naive incorporation of this method lowers performance.

\begin{figure}[tbp]
\centering
\includegraphics[width=\linewidth]{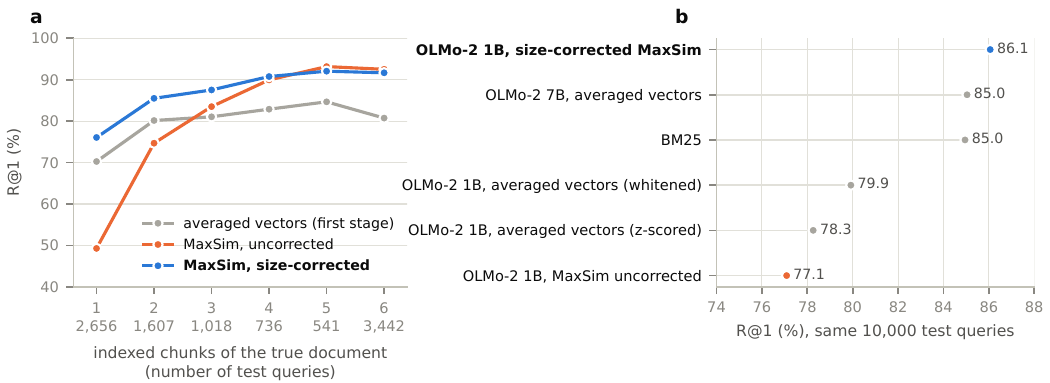}
\caption{\textbf{Correcting for document length improves MaxSim performance.}
OLMo-2 1B on the 99,831-document benchmark, 10,000 test queries.
Token-level matching (MaxSim) re-orders the 100 documents ranked highest by averaged hidden states.
\textbf{a,} R@1 by the number of indexed chunks of each query's true document.
\textbf{b,} R@1 of all methods on the same 10,000 queries.}
\label{fig:olmo-maxsim}
\end{figure}

We investigate this phenomenon with OLMo-2 1B on an earlier benchmark with 99,831 pretraining documents, about half of them are web pages and the rest being code, scientific papers, Wikipedia articles and mathematics. We use the same setting of one held-out chunk per document as the query (4,000 validation and 10,000 test queries of split 0). Re-ranking the 100 highest-ranked documents with MaxSim lowered R@1 from 78.3\% to 77.1\%, and an earlier run on the one-million-document sample found a similar drop from 61.5\% to 57.1\%. The root cause of this performance degradation is the uneven length of the source documents. A document takes part with all of its indexed chunks, between one and six, so a long document has up to six times as many tokens to match against. With more tokens to choose from, the best match tends to be higher even for a document that is not the source, preferring long documents whether or not they are the correct source. \Cref{fig:olmo-maxsim}a demonstrates that, when the true document had a single indexed chunk, MaxSim ranked it first for only 49\% of queries, compared with 70\% for the averaged vectors.

A correction term removes the bias towards longer documents. We rank documents by
\begin{equation}\label{eq:maxsim-size}
 \tilde s(q,D)=s(q,D)-\beta\ln N_D ,
\end{equation}
where $s(q,D)$ is the MaxSim score of document $D$, $N_D$ is the number of tokens it contributes, and $\beta$ is a parameter fitted on validation queries without using their true source. With the fitted correction of $\beta=0.0316$, MaxSim raised R@1 from 78.3\% to 86.1\%. Short documents gained the most, from 49\% to 76\% for documents with one indexed chunk, while long documents maintained their accuracy (\cref{fig:olmo-maxsim}a). On the same queries, the 1B model with corrected MaxSim outperformed both BM25 and the 7B model's averaged vectors (\cref{fig:olmo-maxsim}b). The correction also carries over to the one-million-document sample. In a smaller check with 1,000 test queries, where the 1B model's token states re-ranked the 7B model's top 20 documents, it turned a loss of 11.6 points into a gain of 3.6 points, with $\beta$ unchanged.

\paragraph{The length correction}
For a document that is not the source, MaxSim compares each query token with all $N$ tokens of the document and keeps only the largest of these $N$ similarities. For intuition, treat these similarities as independent random draws. The best of more draws tends to be higher even when none of them is a real match, but with diminishing returns, since one added token becomes the new best only with probability $1/(N+1)$. So the expected best match therefore grows roughly at $\ln N$. Subtracting $\beta\ln N$ removes the gain from length alone. BM25's length normalization~\citep{robertson2009} and the statistics of sequence alignment scores~\citep{karlin1990methods} correct for the same effect. We fit $\beta$ such that, among the 100 candidates of each validation query, the corrected score no longer rises with $\ln N_D$ on average.
We also checked this empirically. For 400 validation queries, we compared each query with the first 1, 2, \dots, 6 chunks of the same document. For documents that are not the source, the score rose by 0.046 for each unit of $\ln N$. True sources rose faster, by 0.076, because their extra chunks contain real matches, so the correction does not take away their advantage. The result is not sensitive to the exact value of $\beta$. Any value from 0.03 to 0.05 gives a gain of 7.5 to 8.6 points. Counting length in chunks instead of tokens gives the same result. GenSLM needs no correction, because the candidates of a query there differ in length by only about 3\%.

%% file: alg/gold_algorithm.tex
\begin{algorithm}[tbp]
\caption{Review pages and the works they review}
\label{alg:outlet-works}
\begin{algorithmic}[1]
\Require $\mathcal{P}$: the index of pages from different outlets; an LLM extractor $E$
\Ensure  Works $w=(o,t,c)$ (outlet, title, creator), each with its review pages $R_w$
\Statex \textit{\# Candidate review pages}
\ForAll{pages $d \in \mathcal{P}$}
   \State $T_d \gets$ titles in quotation marks in $d$: at most 10 words, quoted at least twice in $d$,
          and present in the first 2{,}000 characters
   \If{$T_d \neq \emptyset$ \textbf{and} a review cue is in the first 3{,}000 characters}
          \Comment{e.g.\ ``the novel''}
      \State keep $d$ as a candidate \Comment{305 pages}
   \EndIf
\EndFor
\Statex \textit{\# Pages that review one work}
\ForAll{candidates $d$}
   \State $E$ reads the first 3{,}000 characters of $d$ and returns: is it a review, of several works,
          its confidence, and the work's title $t$, type, year and creator $c$
   \If{a review \textbf{and} of one work \textbf{and} confidence $\neq$ low \textbf{and} $t$ occurs in $d$ (ignoring case)}
      \State record work $(\mathrm{outlet}(d), t, c)$ with review page $d$ \Comment{135 pages}
   \EndIf
\EndFor
\State merge works with the same outlet and title (ignoring case) \Comment{132 works}
\State $R_w \gets$ all review pages of work $w$
\end{algorithmic}
\end{algorithm}

\begin{algorithm}[tbp]
\caption{Whether a page is about a work}
\label{alg:outlet-subject}
\begin{algorithmic}[1]
\Function{Mentions}{$d, t, c$} \Comment{how often page $d$ names the work}
   \State $n \gets$ occurrences of title $t$ in $d$ (case-sensitive, whole words)
   \If{$n > 0$ \textbf{and} $t$ has at most one word outside a stop list}
          \Comment{``Sun'', ``Them'', ``Pina''}
      \If{the creator $c$ is named in full in $d$}
         \State \Return $n$
      \Else
         \State \Return the number of quoted occurrences of $t$ \Comment{``Sun'' counts, Sun does not}
      \EndIf
   \EndIf
   \State \Return $n$
\EndFunction
\Statex
\Function{MainSubject}{$d, t, c$} \Comment{is the work the main subject of $d$?}
   \State $n \gets$ \Call{Mentions}{$d, t, c$}
   \State \Return $n \ge 3$ \textbf{or} ($n = 2$ \textbf{and} \Call{Mentions}{first 1{,}500 characters of $d$, $t$, $c$} $\ge 1$)
\EndFunction
\end{algorithmic}
\end{algorithm}

\begin{algorithm}[tbp]
\caption{Gold documents and hard negatives for a review request}
\label{alg:outlet-gold}
\begin{algorithmic}[1]
\Require a work $w=(o,t,c)$ with its review pages $R_w$ (\cref{alg:outlet-works}); the outlet pages $\mathcal{P}$,
         of which $\mathcal{P}_o$ are those of outlet $o$; BM25 over the whole index
\Ensure  gold set $G_w$ and hard negatives $N_w$
\Statex \textit{\# The outlet's own pages about the work}
\State $G_w \gets R_w \cup \{d \in \mathcal{P}_o : \Call{MainSubject}{d,t,c}\}$
\Statex \textit{\# Copies of the review on other sites}
\ForAll{review pages $r \in R_w$}
   \State $s_1, s_2 \gets$ the two longest sentences of 80--400 characters in characters 500--8{,}000 of $r$
   \ForAll{$d$ among the top 20 BM25 documents for $s_1$ or $s_2$, with $d \notin \mathcal{P}_o$}
      \If{$d$ contains verbatim a 120-character span of $r$ starting at character $500 + 400k$}
         \State $G_w \gets G_w \cup \{d\}$
      \EndIf
   \EndFor
\EndFor
\Statex \textit{\# Hard negatives: other outlets' pages about the work}
\State $N_w \gets \{d \in \mathcal{P} \setminus \mathcal{P}_o : \Call{MainSubject}{d,t,c}\}$
\Statex \textit{\# Passing mentions in the outlet: neither gold nor negative}
\State $M_w \gets \{d \in \mathcal{P}_o \setminus G_w : \Call{Mentions}{d,t,c} \ge 1\}$
\end{algorithmic}
\end{algorithm}

%% file: appendix-experiments-genslm.tex
\section{Supplementary material for GenSLM}
\label{app:genslm}

\begin{figure}[tbp]
\centering
\includegraphics{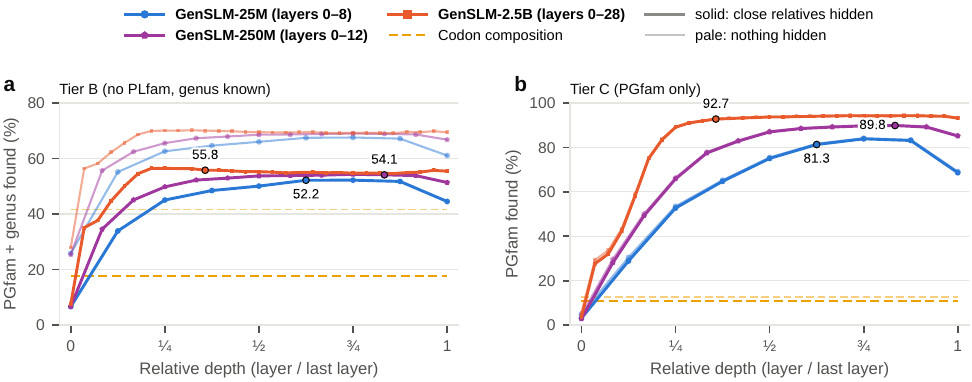}
\caption{\textbf{Recovery by layer for tier-B and tier-C queries on the 1M-gene sample.}
GenSLM-25M (layers 0--8), GenSLM-250M (0--12) and GenSLM-2.5B (0--28) by relative depth (layer divided by the last layer; 0 is the token embedding), whitened at every layer; codon composition as an orange dashed horizontal line. Solid: close relatives hidden; pale: nothing hidden. On each solid curve, the ringed dot and number mark the best single layer, chosen on tier-A genes ($Q_{\mathrm{V}}$). Vertical axes differ between panels.
\textbf{a,} Tier B, scored on the (PGfam, genus) pair.
\textbf{b,} Tier C, scored on the PGfam; GenSLM-2.5B reaches 94.3\% at layer 20 with close relatives hidden.}
\label{fig:genslm-layers}
\end{figure}

\begin{figure}[tbp]
\centering
\includegraphics{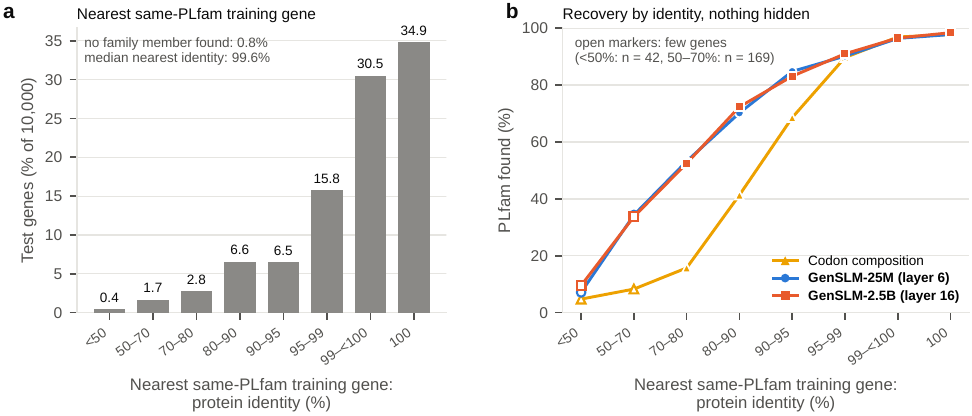}
\caption{\textbf{Protein identity of each query's nearest same-PLfam training gene in the training set, and recovery by that identity} (E3, \cref{tab:genslm-app-e3}).
\textbf{a,} Share of all 10{,}000 queries in each identity bin of the nearest same-PLfam training gene (0.8\% have none). The bin labelled 99--$<$100 is $[0.99,1)$.
\textbf{b,} PLfam recovery per bin for codon composition, GenSLM-25M (layer 6) and GenSLM-2.5B (layer 16); bins of fewer than 200 queries have open markers. Bins are unequal in width.}
\label{fig:genslm-identity}
\end{figure}

This appendix specifies the GenSLM experiments behind \cref{fig:genslm-thumbnail,fig:genslm-intro-size,fig:genslm-intro-hard,fig:genslm-layers,fig:genslm-pooling,fig:genslm-full-tiers,fig:genslm-full-layers,fig:genslm-identity} and tabulates their results. Much of this section was written by LLMs that were given access to our code and instructed to document the procedures. This is done for the sake of reproducibility and careful documentation. The material has been verified by the authors.

Notation follows \cref{sec:methods-overview}: $h_{\ell,t}(x)$ is the hidden state of layer $\ell$ at token position $t$ of gene $x$, $L_x$ the number of tokens of $x$, $z_\ell(x)$ is its pooled vector and $e_\ell(x)$ is the normalized vector that is compared.
\subsection{Methods}\label{app:genslm-methods}

There are three experiments, all searching training genes with held-out test genes as queries (terms are defined in \cref{app:genslm-data}).
E1 searches a family-stratified sample of one million training genes (the \emph{1M-gene sample}); it underlies all analyses of layers, model size, hidden close relatives, first codons and MaxSim.
E2 searches the full training set with every test gene, layer by layer.
E3 searches the full training set with 10{,}000 test genes to relate recovery to how similar each query is to its closest training gene of the same family.
\Cref{tab:genslm-app-overview} lists what each figure and table uses.

\begin{table}[h]
\centering
\scriptsize
\begin{tabular}{p{2.3cm}p{1.4cm}p{1.9cm}p{2.3cm}p{1.9cm}p{1.4cm}p{1.6cm}}
\toprule
Figure / table & Index & Queries & Normalization & Layer & Candidates kept $K$ & Hiding \\
\midrule
\cref{fig:genslm-intro-size}a, \cref{tab:genslm-app-size} & E1 & $Q_{\mathrm{A}}$ & raw (GenSLM layer 0); whitened (other layers, codon composition) & 0; best single; last & 2{,}048 & none \\
\cref{fig:genslm-intro-size}b,c, \cref{tab:genslm-app-maxsim} & E1 & $Q_{\mathrm{A}}$ & whitened (layer 0 included); MaxSim on whitened token states & every layer & 2{,}048; MaxSim 100 & none \\
\cref{fig:genslm-intro-hard}a, \cref{tab:genslm-app-cutoffs} & E1 & $Q_{\mathrm{A}}$ & whitened & best single & 2{,}048 & none; $\tau\in\mathcal{T}$ \\
\cref{fig:genslm-intro-hard}b, \cref{tab:genslm-app-tier-results} & E1 & $Q_{\mathrm{A}}$, $Q_{\mathrm{B}}$, $Q_{\mathrm{C}}$ & whitened & best single & 2{,}048 & none; close relatives \\
\cref{fig:genslm-intro-hard}c, \cref{fig:genslm-pooling}a, \cref{tab:genslm-app-prefix} & E1 & $Q_{\mathrm{A}}$, first $k$ codons & whitened & per $k$ (\cref{app:genslm-prefix}); whole gene: best single & 2{,}048 & none; close relatives \\
\cref{fig:genslm-layers} & E1 & $Q_{\mathrm{B}}$, $Q_{\mathrm{C}}$ & whitened & every layer & 2{,}048 & none; close relatives \\
\cref{fig:genslm-pooling}b & E1 & $Q_{\mathrm{A}}$, first $k$ codons & whitened & every layer & 2{,}048 & close relatives \\
\cref{fig:genslm-pooling}c & E1 & $Q_{\mathrm{A}}$ & MaxSim on whitened token states & every layer & 100 & close relatives \\
\cref{fig:genslm-full-tiers,fig:genslm-full-layers}, \cref{tab:genslm-app-e2} & E2: all training genes & every test gene & raw & every layer & 50 (rank 1 used) & none \\
\cref{fig:genslm-identity}, \cref{tab:genslm-app-e3} & E3: all training genes & 10{,}000 tier-A test genes & whitened & 6 (25M), 16 (2.5B) & 2{,}048 (rank 1 used) & none \\
\cref{fig:genslm-thumbnail} & \multicolumn{6}{p{11cm}}{schematic; the example gene (\emph{E.~coli} \emph{rpoB}, 1{,}343 codons) and the index size are from the data, the retrieved neighbours are illustrative} \\
\bottomrule
\end{tabular}
\caption{\textbf{What each GenSLM figure and table uses.} Query sets: \cref{tab:genslm-app-queries}; normalization, $K$ and recovery: \cref{app:genslm-search}; hiding: \cref{app:genslm-hiding}.}
\label{tab:genslm-app-overview}
\end{table}

\subsubsection{Data, labels and tiers}\label{app:genslm-data}

A \emph{gene} is a DNA sequence that encodes one protein; read in consecutive triplets (\emph{codons}), it translates into the protein's amino-acid sequence.
A \emph{genome} is the DNA of one sequenced organism, and the same gene sequence can occur in many genomes.
A \emph{protein family} groups proteins of the same annotated function; a \emph{genus} groups closely related species.

The data are the training (88{,}701{,}748 genes) and test (11{,}087{,}798 genes) splits of the GenSLM corpus~\citep{zvyagin2023}, whose unit is one DNA sequence; the same sequence can occur more than once.
Each sequence is linked by exact sequence match to the genes of the Bacterial and Viral Bioinformatics Resource Center (BV-BRC) and inherits, from the label table, one PATRIC global protein family (\emph{PGfam}, spanning genera), a set of PATRIC local protein families (\emph{PLfams}, each confined to one genus; usually none or one, 1.9\% of training genes have more than one), and the list of genomes that carry the sequence.
Each genome carries a lineage in the Genome Taxonomy Database (GTDB)~\citep{parks2026gtdb}; a gene's \emph{genera} are the GTDB genera of its genomes, counting only genomes whose lineage is resolved at the rank of genus. GTDB genera are distinct taxa (\emph{Escherichia} and \emph{Escherichia\_A} are different genera), and a gene with no such genome has no genus. 
A gene's \emph{(PGfam, genus) pairs} combine its PGfam with each of its genera.
The data from BV-BRC is exactly what was published with~\citep{zvyagin2023}; the GTDB data is current as of September 2026. 

A retrieved training gene is \emph{correct} for a query if it shares at least one value of the scored label with the query; a retrieved gene without a label of that kind is incorrect.
Each test gene belongs to one tier, which fixes the scored label (\cref{tab:genslm-app-tiers}).

\begin{table}[tbp]
\centering
\small
\begin{tabular}{lp{4.0cm}rp{2.6cm}p{2.6cm}}
\toprule
Tier & Definition & Test genes & Scored on (E1) & Scored on (E2) \\
\midrule
A & at least one PLfam & 8{,}595{,}042 (77.5\%) & PLfam & PLfam \\
B & no PLfam, at least one genus & 2{,}062{,}568 (18.6\%) & (PGfam, genus) pair & genus; PGfam (separately) \\
C & no PLfam, no genus & 430{,}188 (3.9\%) & PGfam & PGfam \\
\bottomrule
\end{tabular}
\caption{\textbf{Gene tiers and the label each is scored on.}}
\label{tab:genslm-app-tiers}
\end{table}

\subsubsection{Models and representations}\label{app:genslm-models}

We use the GenSLM foundation models pretrained on BV-BRC genes~\citep{zvyagin2023} (not the variants fine-tuned on SARS-CoV-2 genomes): GPT-NeoX decoders with rotary position embeddings, a context of 2{,}048 tokens and a vocabulary of the 64 codons plus five special tokens (\cref{tab:genslm-app-models}). They are used frozen, with fp16 arithmetic in the forward pass.

\begin{table}[tbp]
\centering
\small
\begin{tabular}{lrrrr}
\toprule
Model & Blocks $N$ & Width $d$ & MLP width & Heads \\
\midrule
GenSLM-25M & 8 & 512 & 2{,}048 & 8 \\
GenSLM-250M & 12 & 1{,}840 & 2{,}048 & 16 \\
GenSLM-2.5B & 28 & 3{,}840 & 4{,}096 & 32 \\
\bottomrule
\end{tabular}
\caption{\textbf{GenSLM models.} Hidden states $\ell=0,\dots,N$.}
\label{tab:genslm-app-models}
\end{table}

\paragraph{Tokens and hidden states.}
A gene of $n$ bases is cut into consecutive codons from its first base.
A codon whose three bases are in $\{\mathrm{A}, \mathrm C, \mathrm G, \mathrm T\}$ is its own token; any other codon, and a final fragment of one or two bases (if the number of bases is not a multiple of 3), is the unknown token.
No special token is added, and every gene is truncated to its first 2{,}048 tokens, so $L_x=\min(\lceil n/3\rceil,2048)$.
Layer $\ell=0$ is the token-embedding output, layers $1,\dots,N-1$ are the block outputs, and layer $N$ is the last block's output after the final layer normalization.

\paragraph{Pooled vectors.}
The pooled vector of a gene is the mean of its hidden states over all $L_x$ positions; unlike \cref{eq:pooling}, the unknown token is included.
The \emph{first-$k$} pooled vector, $k\in\{8,32,128\}$, is the mean over the first $\min(k,L_x)$ positions; because attention is causal, it is what the model computes from the first $k$ codons alone.
Index (training-gene) vectors are stored as 8-bit floating-point numbers (E5M2, without scaling, rounded to nearest) and E1 query vectors as 16-bit floats (fp16); in E2 and E3, GenSLM-2.5B query vectors are 8-bit and GenSLM-25M query vectors 16-bit.

\paragraph{Codon composition.}
The baseline represents a gene by the relative frequencies of the 64 codons among its first $\min(\lfloor n/3\rfloor,2048)$ complete codons; codons containing other characters are skipped.
First-$k$ compositions use the first $\min(\lfloor n/3\rfloor,k)$ codons.
Codon composition has no layer choice; its vectors are normalized and searched like pooled vectors.

\subsubsection{Normalization, search, and scoring}\label{app:genslm-search}

A search compares a query with every index vector by $\langle e_\ell(q),e_\ell(c)\rangle$ and keeps the $K$ highest-scoring index genes in order: $K=2{,}048$ in E1 and E3, $K=50$ in E2.
\emph{Recovery} is the fraction of queries whose highest-ranked candidate (with hiding, the highest-ranked candidate not hidden) is correct; a query with no correct gene in the index counts as a miss. The value of $K$ is relevant only in experiments where some genes are hidden (in which case $K$ must be large enough that some non-hidden matches are still present) and when MaxSim re-ranking is done on the top 100 (in which case we need $K \ge 100$).
Genes used to construct index are always from the training set, while those used for queries are always from the test set.
Exactly tied scores, such as those of identical training sequences, are ordered arbitrarily.

Vectors are compared either by \emph{raw cosine}, $e_\ell(x)=z_\ell(x)/\|z_\ell(x)\|_2$, or after full-rank PCA \emph{whitening},
\begin{equation}\label{eq:genslm-whiten}
e_\ell(x)=\frac{A_\ell\,(z_\ell(x)-\mu_\ell)}{\|A_\ell\,(z_\ell(x)-\mu_\ell)\|_2},\qquad A_\ell=\mathrm{diag}\bigl(\max(\lambda_i,\,10^{-6}\lambda_{\max})^{-1/2}\bigr)\,U^\top,
\end{equation}
where $\mu_\ell$ is the mean and $U\,\mathrm{diag}(\lambda_1,\dots,\lambda_d)\,U^\top$ the eigendecomposition of the sample covariance (normalized by $|F|-1$) of the stored pooled vectors of a fixed set $F$ of 1{,}000{,}000 training genes drawn uniformly at random, the same genes for every model and layer.
Which results are whitened is given in \cref{tab:genslm-app-overview}.

\subsubsection{Protein identity, hiding and answerability}\label{app:genslm-hiding}

Each gene is translated in its entirety with the standard genetic code, codon by codon (an alternative start codon translates to its usual amino acid).
Codons with other characters become X, a final partial codon is dropped, a terminal stop is removed, and internal stops are kept.
The identity of proteins $x$ and $y$ is defined as
\begin{equation}\label{eq:genslm-identity}
\texttt{protein-identity}(x, y) =
1-\frac{\texttt{edit-distance}(x,y)}
{\max\{\texttt{length}(x),\texttt{length}(y)\}},
\end{equation}
where $\texttt{edit-distance}$ is the unit-cost edit distance over amino acids.

\emph{Hiding} removes candidates from the ranked list before the prediction is read; it does not depend on labels.
At a cutoff $\tau\in\mathcal{T}=\{1.0,0.99,0.95,0.90,0.80\}$, every candidate whose protein has identity $\geq\tau$ to the query's protein is hidden, and the highest-ranked remaining candidate among the $K$ is the prediction (a miss if none remains).
A \emph{close relative} of a query is any training gene with identity $\geq0.80$ to it, regardless of its label; ``close relatives hidden'' means $\tau=0.80$, and ``nothing hidden'' means no cutoff.
A query is \emph{answerable} at $\tau$ if the full index, not only its top $K$, contains a gene with the query's scored label and identity $<\tau$; recovery at $\tau$ is computed over the answerable queries, which are the same for every method.
At $\tau=0.80$, 68.2\% of tier-A, 73.9\% of tier-B and 99.97\% of tier-C queries are answerable; tier-C queries are scored on a PGfam, which spans many genera, so distant genes of the same family almost always exist.

\subsubsection{E1: the 1M-gene sample}\label{app:genslm-e1}

\paragraph{The sample.}
The index is drawn from the training genes with exactly one PLfam and at most 2{,}048 codons (so not truncated; 66{,}945{,}897 genes) in six steps:
\begin{enumerate}
\item draw 3{,}000{,}000 genes uniformly at random;
\item remove genes whose PLfam has fewer than two members in the draw (2{,}542{,}670 remain);
\item keep whole PLfams in random order until at least 1{,}100{,}000 genes are kept (1{,}100{,}001);
\item remove duplicate DNA sequences, keeping the first in training order;
\item again remove PLfams with fewer than two members, since deduplication can create new single-member families;
\item keep whole PLfams in random order until at least 1{,}000{,}000 genes are kept.
\end{enumerate}
The result has 1{,}000{,}001 genes, each with exactly one PLfam and one PGfam, constituting a total of 140{,}011 PLfams.
Tier-B and tier-C queries are searched against the same sample; since every sample gene has one PGfam, a retrieved gene is correct for a tier-B query if its PGfam equals the query's and they share a genus. E2 instead reports genus and PGfam separately.

\paragraph{Query sets.}
Each query set is a uniform random draw of 10{,}000 test genes from its pool (\cref{tab:genslm-app-queries}); test genes identical to a sample gene are kept.

\begin{table}[tbp]
\centering
\small
\begin{tabular}{lp{6.6cm}lp{3.0cm}}
\toprule
Set & Pool of test genes & Scored on & Used for \\
\midrule
$Q_{\mathrm{A}}$ & exactly one PLfam, at most 2{,}048 codons (no truncation), PLfam present in the sample & PLfam & all tier-A results in E1 \\
$Q_{\mathrm{V}}$ & the same pool, disjoint from $Q_{\mathrm{A}}$ & PLfam & choice of the whole-gene and first-$k$ layers and of the MaxSim variant \\
$Q_{\mathrm{B}}$ & tier B, with a (PGfam, genus) pair present in the sample; any length (truncated at 2{,}048 tokens) & pair & tier-B results \\
$Q_{\mathrm{C}}$ & tier C, with its PGfam present in the sample; any length (truncated at 2{,}048 tokens) & PGfam & tier-C results \\
\bottomrule
\end{tabular}
\caption{\textbf{Query sets of E1} (10{,}000 test genes each).}
\label{tab:genslm-app-queries}
\end{table}

\paragraph{Layer selection.}\label{app:genslm-layers}
For each model, every layer is searched with $Q_{\mathrm{V}}$ using whitened pooled vectors, and the \emph{best single layer} is the one with the highest recovery with nothing hidden, the lower layer winning ties: layer 5 of GenSLM-25M, layer 10 of GenSLM-250M and layer 10 of GenSLM-2.5B.
It is chosen on tier-A genes and used unchanged for tiers B and C and for every whole-gene result quoted ``at the best single layer''; first-codon queries have their own layer (below).

\paragraph{Layer 0.}\label{app:genslm-layer0}
The pooled layer 0 is an affine function of the frequencies of the 65 possible tokens (64 codons and the unknown token), so after centring it spans at most 64 of the $d$ dimensions.
In the remaining directions the stored vectors differ only by rounding, and full-rank whitening scales these directions up to the eigenvalue floor; whitened layer-0 results, and MaxSim at layer 0, are therefore dominated by rounding noise and depend on the storage precision.
Layer 0 of each GenSLM is therefore also searched with raw cosine; this \emph{unwhitened layer 0} appears only in \cref{fig:genslm-intro-size}a.
Codon composition has a single such direction (its frequencies sum to one); on $Q_{\mathrm{A}}$ raw and whitened codon composition recover 84.9\% and 84.9\% with nothing hidden, and 39.4\% and 41.6\% with close relatives hidden.

\paragraph{First codons.}\label{app:genslm-prefix}
First-$k$ queries use the first-$k$ pooled vector (for codon composition, the first-$k$ composition), whitened with the layer's whole-gene fit and searched against the unchanged index of whole genes.
Hiding and answerability use the whole query protein.
Each GenSLM has a layer per $k$, chosen like the best single layer but with the $Q_{\mathrm{V}}$ genes cut to their first $k$ codons: layers 1, 1 and 7 for GenSLM-25M, 1, 2 and 10 for GenSLM-250M, and 1, 6 and 7 for GenSLM-2.5B ($k=8$, 32, 128); the same layer is used with close relatives hidden.

\paragraph{MaxSim re-ranking.}\label{app:genslm-maxsim}
For a query and a layer, the 100 highest-ranked genes of the whitened pooled-vector search (before hiding) are re-ordered by the symmetric MaxSim of \cref{eq:maxsim}.
Its token states are the hidden states of query and candidate at that layer over all positions, unknown tokens included, computed by the model with fp16 arithmetic for this purpose rather than stored; each is whitened with \cref{eq:genslm-whiten} (mean $\mu_\ell$ subtracted) and normalized.
Whitened or raw (only normalized) token states are chosen per model by the mean $Q_{\mathrm{V}}$ recovery, with close relatives hidden, over the re-ranked layers; both models use whitened states.
The re-ordered list is scored with the same cutoffs and answerable queries; a query with no correct candidate among the 100 that is not hidden is a miss.
For comparison, the \emph{pooled vector within the top 100} scores the original order of the same 100 genes, and the \emph{ceiling} is the share of answerable queries with a correct, unhidden gene among them.
The rationale for doing re-ranking before hiding is to isolate its effect from the choice of candidates. With close relatives hidden all 100 genes are sometimes hidden, which rarely happens over 2{,}048 candidates; the pooled vector within the top 100 therefore recovers less than the full search.

\subsubsection{E2: the full training set by layer}\label{app:genslm-full}
Every test gene is searched against all training genes, one layer at a time, for GenSLM-25M (all 9 layers) and GenSLM-2.5B (all 29), by raw cosine, keeping the top 50; rank 1 is scored, nothing hidden, on the labels of \cref{tab:genslm-app-tiers}.
E2 compares layers and models without whitening.
Candidates are selected with reduced-precision scores and rescored at full precision, which is exact up to score ties within $10^{-5}$.
The best layer of each curve in \cref{fig:genslm-full-tiers,fig:genslm-full-layers} is chosen on the same queries it is reported on.

\subsubsection{E3: nearest same-PLfam training genes in the full training set}\label{app:genslm-e3}
A uniform random sample of 10{,}000 tier-A test genes (any number of PLfams, any length) is searched against all training genes with codon composition, GenSLM-25M layer 6 and GenSLM-2.5B layer 16, each whitened; rank 1 is scored on PLfam, nothing hidden.
The layers are the best raw-cosine layers for tier-A PLfam in E2, chosen on all tier-A test genes (which include these queries), and are used with whitening without re-selection.
A query's \emph{nearest same-PLfam training gene} is its most identical training gene among those sharing a PLfam with it; unlike a close relative, it is defined by the label.
Identity bins are half-open, $[a,b)$, with the top bin containing only identity 1.
The 80 queries (0.8\%) whose PLfam has no training member have no nearest same-PLfam training gene; they are included in the totals (as misses) but in no bin.

\subsection{Results}\label{app:genslm-results}

In the figures, an axis ``X found (\%)'' is the recovery of label X.

\subsubsection{Numbers behind the Introduction figures}\label{app:genslm-intro-numbers}
With whole genes, every GenSLM recovers more than codon composition at every cutoff and in every tier, and the gap widens as closer relatives are hidden.
\Cref{tab:genslm-app-size,tab:genslm-app-maxsim,tab:genslm-app-cutoffs,tab:genslm-app-tier-results,tab:genslm-app-prefix} give the values plotted in \cref{fig:genslm-intro-size,fig:genslm-intro-hard} (E1; whitened pooled vectors at the best single layers unless stated).
The best single layer is chosen on $Q_{\mathrm{V}}$; on $Q_{\mathrm{A}}$ it is also the best layer for GenSLM-2.5B (tied with layer 13), and the $Q_{\mathrm{A}}$-best layer is higher by 0.16 points for GenSLM-25M (layer 6, 96.66\% against 96.50\%) and 0.14 points for GenSLM-250M (layer 8, 97.11\% against 96.97\%).

\begin{table}[tbp]
\centering
\small
\begin{tabular}{lrrrrr}
\toprule
 & Layer 0, unwhitened & \multicolumn{2}{c}{Best single layer} & \multicolumn{2}{c}{Last layer} \\
\cmidrule(lr){3-4}\cmidrule(lr){5-6}
Model & recovery & layer & recovery & layer & recovery \\
\midrule
GenSLM-25M & 85.8 & 5 & 96.5 & 8 & 94.6 \\
GenSLM-250M & 85.5 & 10 & 97.0 & 12 & 96.5 \\
GenSLM-2.5B & 85.1 & 10 & 97.4 & 28 & 97.1 \\
\midrule
Codon composition & \multicolumn{5}{c}{84.9} \\
\bottomrule
\end{tabular}
\caption{\textbf{Tier-A PLfam recovery (\%) by model size, nothing hidden} (\cref{fig:genslm-intro-size}a; $Q_{\mathrm{A}}$). Layer 0 whitened (as in \cref{fig:genslm-intro-size}b,c): 64.5, 62.9 and 68.6.}
\label{tab:genslm-app-size}
\end{table}

\begin{table}[tbp]
\centering
\small
\begin{tabular}{rrrrr}
\toprule
 & \multicolumn{2}{c}{GenSLM-25M} & \multicolumn{2}{c}{GenSLM-2.5B} \\
\cmidrule(lr){2-3}\cmidrule(lr){4-5}
Layer & pooled & MaxSim & pooled & MaxSim \\
\midrule
0 & 64.5 & 73.8 & 68.6 & 72.3 \\
1 & 91.3 & 94.7 & 92.8 & 94.7 \\
2 & 94.9 & 96.5 & 93.4 & 95.3 \\
3 & 95.6 & 97.2 & 95.0 & 96.7 \\
4 & 96.2 & 97.6 & 96.3 & 97.6 \\
5 & \textbf{96.5} & \textbf{97.5} & 97.1 & 97.6 \\
6 & 96.7 & 97.4 & 97.3 & 97.6 \\
7 & 96.5 & 97.5 & 97.2 & 97.6 \\
8 & 94.6 & 97.3 & 97.3 & 97.6 \\
10 & & & \textbf{97.4} & \textbf{97.6} \\
12 & & & 97.4 & 97.6 \\
16 & & & 97.3 & 97.5 \\
20 & & & 97.3 & 97.5 \\
24 & & & 97.3 & 97.4 \\
28 & & & 97.1 & 97.5 \\
\bottomrule
\end{tabular}
\caption{\textbf{Tier-A PLfam recovery (\%) by layer, pooled vector and after MaxSim re-ranking of its top 100, nothing hidden} (\cref{fig:genslm-intro-size}b,c). Whitened at every layer, layer 0 included. Bold: the best single layer (chosen on $Q_{\mathrm{V}}$), not the maximum. GenSLM-2.5B layers 9--27 not listed lie between 97.2 and 97.4 (pooled) and between 97.5 and 97.6 (MaxSim).}
\label{tab:genslm-app-maxsim}
\end{table}

\begin{table}[tbp]
\centering
\small
\begin{tabular}{lrrrrr}
\toprule
Hidden threshold $\tau$ & Answerable & Codon comp. & GenSLM-25M & GenSLM-250M & GenSLM-2.5B \\
\midrule
nothing hidden & 100.0 & 84.9 & 96.5 & 97.0 & 97.4 \\
100\% & 99.9 & 84.1 & 96.4 & 96.9 & 97.3 \\
99\% & 99.3 & 81.6 & 95.7 & 96.3 & 96.8 \\
95\% & 94.6 & 71.6 & 90.9 & 92.3 & 93.8 \\
90\% & 87.0 & 60.6 & 87.3 & 89.3 & 91.3 \\
80\% & 68.2 & 41.6 & 79.3 & 83.2 & 86.1 \\
\bottomrule
\end{tabular}
\caption{\textbf{Tier-A PLfam recovery (\%) as relatives above an identity cutoff are hidden} (\cref{fig:genslm-intro-hard}a). Answerable: share of the 10{,}000 queries scored at that cutoff. Best single layers: 5, 10, 10.}
\label{tab:genslm-app-cutoffs}
\end{table}

\begin{table}[tbp]
\centering
\small
\begin{tabular}{llrrrrrrrrr}
\toprule
 & & Answerable & \multicolumn{2}{c}{Codon comp.} & \multicolumn{2}{c}{GenSLM-25M} & \multicolumn{2}{c}{GenSLM-250M} & \multicolumn{2}{c}{GenSLM-2.5B} \\
\cmidrule(lr){4-5}\cmidrule(lr){6-7}\cmidrule(lr){8-9}\cmidrule(lr){10-11}
Tier & Scored on & at 80\% & none & hidden & none & hidden & none & hidden & none & hidden \\
\midrule
B & (PGfam, genus) & 73.9 & 41.7 & 17.8 & 67.5 & 52.2 & 68.9 & 54.1 & 70.0 & 55.8 \\
C & PGfam & 99.97 & 12.9 & 10.8 & 81.7 & 81.3 & 90.1 & 89.8 & 92.9 & 92.7 \\
\bottomrule
\end{tabular}
\caption{\textbf{Recovery (\%) for tiers B and C} (\cref{fig:genslm-intro-hard}b, which shows codon composition, GenSLM-25M and GenSLM-2.5B; tier A: the ``nothing hidden'' and 80\% rows of \cref{tab:genslm-app-cutoffs}). ``none'': nothing hidden; ``hidden'': close relatives hidden, over the answerable queries. Best single layers.}
\label{tab:genslm-app-tier-results}
\end{table}

\begin{table}[tbp]
\centering
\small
\begin{tabular}{lrrrrrrrr}
\toprule
 & \multicolumn{2}{c}{8 codons} & \multicolumn{2}{c}{32 codons} & \multicolumn{2}{c}{128 codons} & \multicolumn{2}{c}{Whole gene} \\
\cmidrule(lr){2-3}\cmidrule(lr){4-5}\cmidrule(lr){6-7}\cmidrule(lr){8-9}
 & none & hidden & none & hidden & none & hidden & none & hidden \\
\midrule
Codon composition & 0.3 & 0.3 & 4.0 & 2.8 & 48.7 & 15.1 & 84.9 & 41.6 \\
GenSLM-25M (layers 1/1/7/5) & 0.5 & 0.5 & 3.4 & 2.4 & 76.1 & 50.9 & 96.5 & 79.3 \\
GenSLM-250M (layers 1/2/10/10) & 1.9 & 1.4 & 16.6 & 6.3 & 90.0 & 68.7 & 97.0 & 83.2 \\
GenSLM-2.5B (layers 1/6/7/10) & 11.0 & 3.9 & 61.6 & 28.1 & 94.9 & 78.6 & 97.4 & 86.1 \\
\bottomrule
\end{tabular}
\caption{\textbf{Tier-A PLfam recovery (\%) from the first codons of each query} (\cref{fig:genslm-intro-hard}c: ``none'' columns without GenSLM-250M; \cref{fig:genslm-pooling}a: all columns). Layers per model: for 8, 32 and 128 codons the layer chosen per $k$ on $Q_{\mathrm{V}}$, for the whole gene the best single layer. Index genes are always whole genes. ``hidden'': close relatives hidden, over the 68.2\% of queries answerable at 80\%.}
\label{tab:genslm-app-prefix}
\end{table}

\subsubsection{Tiers B and C by layer}\label{app:genslm-res-layers}
Every GenSLM layer after the token embedding recovers more tier-B and tier-C labels than codon composition.

For tier B with close relatives hidden, whitened layer 0 recovers 6.7\%, 6.8\% and 7.6\% (GenSLM-25M, -250M, -2.5B); each model's maximum is 52.2\% (layer 6), 54.3\% (layer 9) and 56.5\% (layer 6), and its last layer 44.5\%, 51.4\% and 55.4\%.
For tier C, the GenSLM curves with and without hiding differ by at most 0.4 points at the best single layers; with close relatives hidden GenSLM-25M peaks at layer 6 (83.8\%), and the last layers recover 68.6\%, 85.1\% and 93.2\%.

\subsubsection{First codons and MaxSim by layer}\label{app:genslm-res-pooling}
Recovery from the first codons grows with the number of codons and with model size, and MaxSim re-ranking raises recovery within the top 100 at every layer.

\begin{figure}[tbp]
\centering
\includegraphics{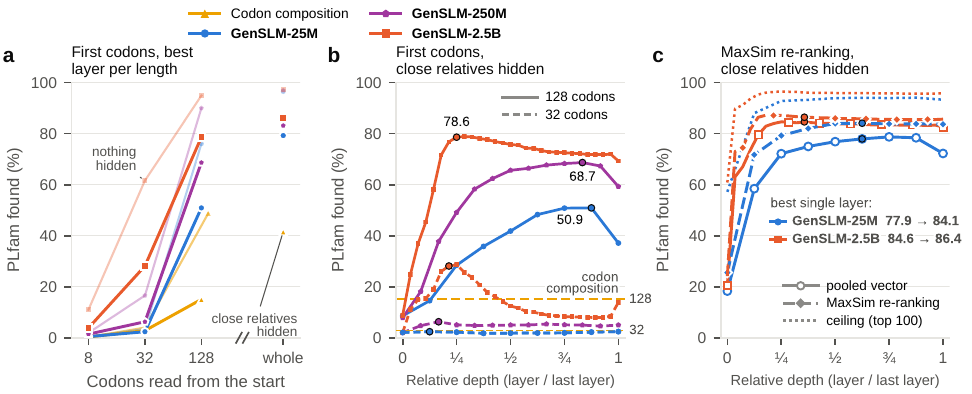}
\caption{\textbf{Tier-A PLfam recovery from the first codons of each query, and MaxSim re-ranking by layer.}
E1, $Q_{\mathrm{A}}$; index genes are always whole genes.
\textbf{a.} Best layer per length: from the first 8, 32 or 128 codons, each point at the layer chosen for that number of codons on $Q_{\mathrm{V}}$, and from the whole gene at the best single layer (\cref{tab:genslm-app-prefix}); solid: close relatives hidden, pale: nothing hidden.
\textbf{b.} The first 128 (solid) and 32 (dashed) codons by relative depth, close relatives hidden; codon composition as orange dashed lines. Ringed dots mark each curve's layer selected for that number of codons, as in \textbf{a}, with the value shown for 128 codons.
\textbf{c.} GenSLM-25M and GenSLM-2.5B with close relatives hidden, by relative depth: the pooled vector within the top 100 (solid, open markers), MaxSim re-ranking of those 100 genes (dashed, filled diamonds), and the ceiling (dotted). Ringed dots mark the best single layers, whose values are listed in the panel.}
\label{fig:genslm-pooling}
\end{figure}

In \cref{fig:genslm-pooling}b, the values from the layers chosen on $Q_{\mathrm{V}}$ from 128 codons with close relatives hidden are 50.9\% (GenSLM-25M, layer 7), 68.7\% (GenSLM-250M, layer 10) and 78.6\% (GenSLM-2.5B, layer 7; its maximum is 78.8\% at layer 8); from 32 codons they are 2.4\%, 6.3\% and 28.1\% (layers 1, 2 and 6; GenSLM-2.5B's maximum is 28.6\% at layer 7, and it recovers 7.9--8.4\% at layers 21--27).
In panel c, at the best single layers, MaxSim raises recovery within the top 100 from 77.9\% to 84.1\% (GenSLM-25M) and from 84.6\% to 86.4\% (GenSLM-2.5B), against ceilings of 94.1\% and 96.1\%; the pooled vector over all 2{,}048 candidates recovers 79.3\% and 86.1\% (\cref{tab:genslm-app-cutoffs}).
From layer 1 on, MaxSim ranges from 71.7\% to 84.1\% for GenSLM-25M and from 73.0\% to 87.2\% for GenSLM-2.5B (both highest at layer 5); at layer 0 it recovers 25.6\% and 24.2\%, against 18.3\% and 20.4\% for the pooled vector within the top 100.

\subsubsection{The full training set by layer}\label{app:genslm-res-full}
\begin{figure}[tbp]
\centering
\includegraphics{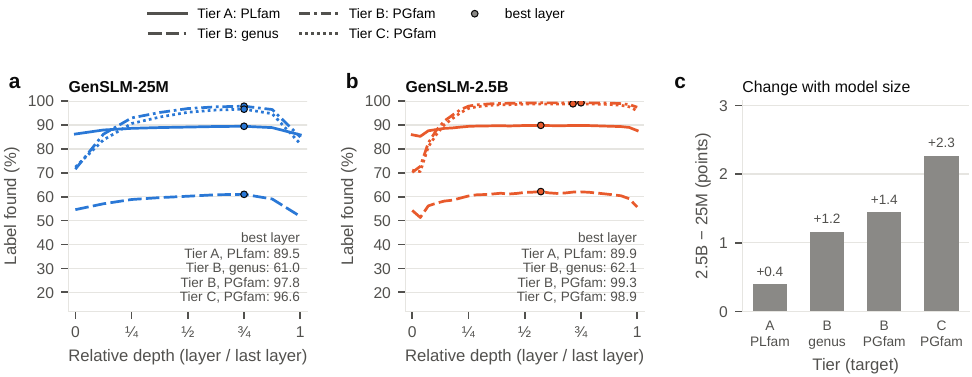}
\caption{\textbf{Recovery by layer with all 88{,}701{,}748 training genes as the index, by model} (E2, \cref{tab:genslm-app-e2}).
\textbf{a, b,} Recovery by relative depth for GenSLM-25M (\textbf{a}) and GenSLM-2.5B (\textbf{b}), same vertical range; line style marks the tier and target. Ringed dots mark each curve's best layer, with values listed in the panel.
\textbf{c,} Best-layer recovery of GenSLM-2.5B minus that of GenSLM-25M, in percentage points, computed before rounding.}
\label{fig:genslm-full-tiers}
\end{figure}

\begin{figure}[tbp]
\centering
\includegraphics{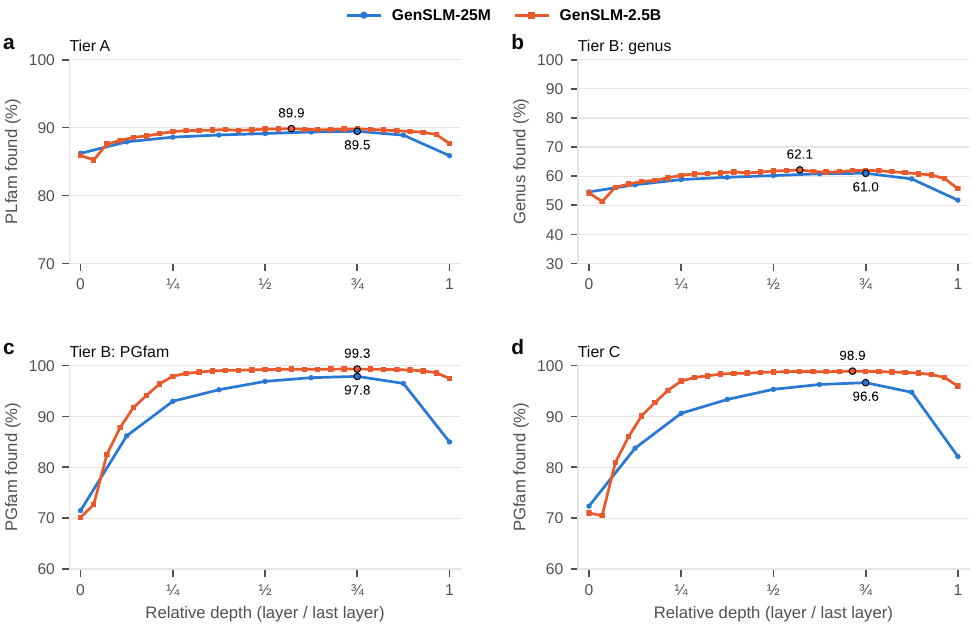}
\caption{\textbf{Recovery by layer with all 88{,}701{,}748 training genes as the index, by target} (E2, \cref{tab:genslm-app-e2}).
The data of \cref{fig:genslm-full-tiers}a,b arranged by target, comparing GenSLM-25M and GenSLM-2.5B within each panel: \textbf{a,} tier A, PLfam; \textbf{b,} tier B, genus; \textbf{c,} tier B, PGfam; \textbf{d,} tier C, PGfam. The ringed dot and number mark each curve's best layer. Panel a starts at 70\%, b at 30\%, c and d at 60\%.}
\label{fig:genslm-full-layers}
\end{figure}

At its best layer GenSLM-2.5B recovers more than GenSLM-25M for every tier and target, and both models peak in their middle-to-late layers.
\Cref{tab:genslm-app-e2} gives every value plotted in \cref{fig:genslm-full-tiers,fig:genslm-full-layers}.

\begin{table}[tbp]
\centering
\scriptsize
\begin{tabular}{rrrrrrrrr}
\toprule
 & \multicolumn{4}{c}{GenSLM-25M} & \multicolumn{4}{c}{GenSLM-2.5B} \\
\cmidrule(lr){2-5}\cmidrule(lr){6-9}
Layer & A PLfam & B genus & B PGfam & C PGfam & A PLfam & B genus & B PGfam & C PGfam \\
\midrule
0 & 86.2 & 54.6 & 71.5 & 72.4 & 85.9 & 54.2 & 70.2 & 71.1 \\
1 & 87.9 & 57.0 & 86.2 & 83.8 & 85.2 & 51.3 & 72.7 & 70.5 \\
2 & 88.6 & 58.8 & 93.0 & 90.6 & 87.6 & 56.2 & 82.5 & 80.9 \\
3 & 88.9 & 59.6 & 95.2 & 93.3 & 88.1 & 57.3 & 87.8 & 86.0 \\
4 & 89.1 & 60.2 & 96.9 & 95.3 & 88.6 & 58.2 & 91.7 & 90.1 \\
5 & 89.4 & 60.8 & 97.6 & 96.3 & 88.8 & 58.5 & 94.1 & 92.7 \\
6 & \textbf{89.5} & \textbf{61.0} & \textbf{97.8} & \textbf{96.6} & 89.1 & 59.4 & 96.4 & 95.1 \\
7 & 88.9 & 59.0 & 96.5 & 94.7 & 89.4 & 60.3 & 97.9 & 96.9 \\
8 & 85.9 & 51.8 & 85.0 & 82.1 & 89.5 & 60.8 & 98.4 & 97.6 \\
9 &  &  &  &  & 89.6 & 60.9 & 98.7 & 98.0 \\
10 &  &  &  &  & 89.6 & 61.1 & 98.9 & 98.3 \\
11 &  &  &  &  & 89.7 & 61.4 & 99.0 & 98.4 \\
12 &  &  &  &  & 89.6 & 61.1 & 99.1 & 98.5 \\
13 &  &  &  &  & 89.7 & 61.4 & 99.1 & 98.6 \\
14 &  &  &  &  & 89.8 & 61.8 & 99.2 & 98.7 \\
15 &  &  &  &  & 89.8 & 61.9 & 99.2 & 98.8 \\
16 &  &  &  &  & \textbf{89.9} & \textbf{62.1} & 99.3 & 98.8 \\
17 &  &  &  &  & 89.7 & 61.6 & 99.2 & 98.8 \\
18 &  &  &  &  & 89.7 & 61.4 & 99.2 & 98.8 \\
19 &  &  &  &  & 89.7 & 61.6 & 99.3 & 98.8 \\
20 &  &  &  &  & 89.8 & 61.9 & 99.3 & \textbf{98.9} \\
21 &  &  &  &  & 89.8 & 62.0 & \textbf{99.3} & 98.9 \\
22 &  &  &  &  & 89.7 & 61.9 & 99.3 & 98.8 \\
23 &  &  &  &  & 89.6 & 61.5 & 99.2 & 98.7 \\
24 &  &  &  &  & 89.5 & 61.2 & 99.2 & 98.6 \\
25 &  &  &  &  & 89.4 & 60.8 & 99.1 & 98.5 \\
26 &  &  &  &  & 89.3 & 60.4 & 98.9 & 98.2 \\
27 &  &  &  &  & 89.0 & 59.2 & 98.5 & 97.6 \\
28 &  &  &  &  & 87.7 & 55.7 & 97.4 & 95.9 \\
\bottomrule
\end{tabular}
\caption{\textbf{Top-1 recovery (\%) by layer with all 88{,}701{,}748 training genes as the index} (E2; raw cosine, nothing hidden; every test gene of the tier: A 8{,}595{,}042, B 2{,}062{,}568, C 430{,}188). Bold: each column's best layer (ties broken by the unrounded values).}
\label{tab:genslm-app-e2}
\end{table}

\subsubsection{Identity of each query's nearest same-PLfam training gene}\label{app:genslm-res-identity}
Recovery rises with the identity of the nearest same-PLfam training gene for all three representations, and the GenSLMs lead codon composition most where that identity is between 50\% and 95\%.

\begin{table}[tbp]
\centering
\small
\begin{tabular}{p{3.5cm}rrrrr}
\toprule
Nearest same-PLfam training gene's identity & Queries & Share (\%) & Codon composition & GenSLM-25M & GenSLM-2.5B \\
\midrule
$[0,0.5)$ & 42 & 0.4 & 4.8 & 7.1 & 9.5 \\
$[0.5,0.7)$ & 169 & 1.7 & 8.3 & 34.3 & 33.7 \\
$[0.7,0.8)$ & 280 & 2.8 & 15.7 & 53.2 & 52.5 \\
$[0.8,0.9)$ & 658 & 6.6 & 41.3 & 70.2 & 72.3 \\
$[0.9,0.95)$ & 652 & 6.5 & 68.6 & 84.8 & 83.1 \\
$[0.95,0.99)$ & 1{,}580 & 15.8 & 89.7 & 90.2 & 91.0 \\
$[0.99,1)$ & 3{,}052 & 30.5 & 96.9 & 96.4 & 96.6 \\
1 (identical) & 3{,}487 & 34.9 & 97.8 & 97.8 & 98.4 \\
none & 80 & 0.8 & & & \\
\midrule
all & 10{,}000 & 100 & 85.6 & 90.0 & 90.4 \\
\bottomrule
\end{tabular}
\caption{\textbf{PLfam recovery (\%) by the identity of each query's nearest same-PLfam training gene} (E3; nothing hidden). Over the 9{,}920 queries that have one, the median identity is 99.6\% (5th percentile 80.2\%).}
\label{tab:genslm-app-e3}
\end{table}

%% file: appendix-theory.tex
\section{Proof of Theorem~\ref{thm:lower_bound}}
\label{app:theory}
The proof follows from some basic facts of information theory and a routine application of Fano's inequality. A survey on such proof techniques can be found in~\cite{scarlett2019introductory}. We first recall some definitions.
\begin{definition}
    Let $X$ and $Y$ be discrete random variables. The \textit{mutual information} between $X$ and $Y$ is
    \[
    I(X;Y) = \mathbb{E}_Y[D(p_{X\mid Y}\,||\,p_X)],
    \]
    where $p_X$ is the probability mass function (PMF) of $X$, $p_{X\mid Y}$ is the joint PMF of $X$, conditioned on $Y$, and $D(\cdot\,||\,\cdot)$ is the \textit{relative entropy}, defined for distributions $P$ and $Q$ on a space $\mathcal{X}$ as
    \[
    D(P\,||\,Q) = \sum_{x \in \mathcal{X}} P(x)\log \frac {P(x)}{Q(x)}.
    \]
\end{definition}
Intuitively, $D(P\,||\,Q)$ is a measure of how well $Q$ approximates $P$, and $I(X; Y)$ is how much information (measured in bits) we learn about $X$ by knowing the value of $Y$.

For our model, we denote the transition probabilities of chain $i$ by
\[
P_i(x,y) := \begin{cases}
  p:=\alpha + \frac {1-\alpha}{|\mathcal{V}|} & \textrm{if }y = \sigma_i(x)\\
  q:=\frac {1-\alpha}{|\mathcal{V}|} & \textrm{otherwise}
\end{cases}
\]
and the distribution of the entire sequence by $P_i^{1:T} = \textrm{law}(S\mid i = i^*)$.

We also recall our notion of the distance between two sources.
\begin{definition}
  The \emph{Hamming distance} between permutations $\sigma_i$ and $\sigma_j$ is
  \[
    \rho_{ij} = \frac{1}{|\mathcal{V}|} \left| \{s \in \mathcal{V} : \sigma_i(s) \ne \sigma_j(s)\} \right|.
  \]
  We denote the average Hamming distance by $\bar \rho = \textrm{mean}\left(\{\rho_{ij}\}_{i,j}\right)$.
\end{definition}

In our case, the relative entropy between the sequences produced by two different sources can be exactly computed.
\begin{lemma}
  For any $i \ne j$,
  \[
    D(P_i^{1:T} \,||\,P_j^{1:T}) =  (T-1)\alpha \rho_{ij} \log \left( 1 + \frac {|\mathcal{V}| \alpha}{1-\alpha} \right) \sim T \alpha \rho_{ij} \log|\mathcal{V}|.
  \]
\end{lemma}
\begin{proof}
  Since the start state is uniform in $\mathcal{V}$, the marginal distribution of each term in the sequence $S$ is uniform in $\mathcal{V}$. Hence, by the chain rule,
  \[
    D(P_i^{1:T}\,||\,P_j^{1:T}) = \sum_{t=2}^{T} E_{s_t}\left[D\left(P_i\left(s_{t-1}, \cdot\right)\,||\,P_j \left( s_{t-1}, \cdot \right) \right)\right].
  \]
  Since each $s_t \sim \mathrm{Unif}(\mathcal{V})$, a term in the above summation is given by
  \begin{equation}
    \label{eq:exp_kl}
    E_{s_t}\left[D\left(P_i\left(s_{t-1}, \cdot\right)\,||\,P_j \left( s_{t-1}, \cdot \right) \right)\right] = \frac{1}{|\mathcal{V}|}\sum_{s\in\mathcal{V}}  D \left( P_i(s, \cdot) \,||\, P_j(s, \cdot) \right).
  \end{equation}
  For a particular $s$,
  \[
    D \left( P_i(s, \cdot) \,||\, P_j(s, \cdot) \right) = \begin{cases}
      0 & \text{if }\sigma_i(s) = \sigma_j(s)\\
      p \log \frac{p}{q} + q \log \frac{q}{p} = \alpha \log \frac{p}{q}& \text{otherwise}.
    \end{cases}
  \]
  The number of terms in the summation in (\ref{eq:exp_kl}) is equal to $|\mathcal{V}| \rho_{ij}$. Combining all of the above then gives
  \[
    D(P_i^{1:T} \,||\,P_j^{1:T}) = \sum_{t=2}^{T} \rho_{ij} \alpha \log \frac{p}{q} = (T-1)\alpha \rho_{ij} \log \frac{p}{q} = (T-1)\alpha \rho_{ij} \log \left( 1 + \frac {|\mathcal{V}| \alpha}{1-\alpha} \right).
  \]
\end{proof}
Using this fact, it is straightforward to bound the mutual information.
\begin{lemma}
  Let $\hat{\i}$ be the estimate for $i^*$ produced by any algorithm for Problem~\ref{prob:markov_sources}. Then
  \[
    I(i^*; \hat\i) \le (T-1) \alpha \bar \rho \log \left( 1 + \frac{|\mathcal{V}|\alpha}{1-\alpha} \right) \sim T \alpha \bar \rho \log|\mathcal{V}|.
  \]
\end{lemma}
\begin{proof}
  We have
  \[
    I(i^*; \hat\i) \overset{\textrm{(a)}}{\le} I(i^*; S) \overset{\text{(b)}}{\le} \frac{1}{k^2} \sum_{i,j} D(P_i \,||\, P_j) = (T-1)\alpha \bar \rho \log \left( 1 + \frac{|\mathcal{V}|\alpha}{1-\alpha} \right),
  \]
  where (a) is the data-processing inequality (e.g., \cite{scarlett2019introductory}, Lemma 1) and (b) is because
  \[
  I(i^*;S) = \mathbb{E}_{i\sim \textrm{Unif}[k]} [D(P_{S\mid i}\,||\,P_S)] = \frac 1 k \sum_{i=1}^k D\left(P_{i}^{1:T}\,\bigg|\bigg|\,\frac 1 k\sum_j P_j^{1:T}\right) \le \frac 1 {k^2} \sum_{i,j=1}^k D\left(P_i^{1:T}\,||\,P_j^{1:T}\right),
  \]
  using the convexity of $D(\cdot\,||\,\cdot)$.
\end{proof}

Now, the result follows from Fano's inequality.
\begin{proof}[Proof of Theorem~\ref{thm:lower_bound}]
  By Fano's inequality (see, e.g., Theorem 1 of \cite{scarlett2019introductory}),
  \[
    P(i^* \ne \hat\i) \ge 1 - \frac {I(\hat\i; i^*) + \log 2}{\log k} \ge 1 - \frac {(T-1) \alpha \bar \rho \log \left( 1 + \frac{|\mathcal{V}|\alpha}{1-\alpha} \right) + \log 2}{\log k} \ge 1 - \varepsilon.
  \]
\end{proof}